\documentclass[11pt]{article}
\usepackage[margin=1in]{geometry}
\usepackage{amsmath,amssymb,amsthm,mathrsfs,graphicx,booktabs,needspace}
\usepackage{subcaption}
\usepackage{flafter}
\usepackage{placeins}
\usepackage{float}
\usepackage{etoolbox}
\apptocmd{\thebibliography}{%
  \small\raggedright
  \setlength{\itemsep}{2pt}\setlength{\parsep}{0pt}%
  \setlength{\baselineskip}{11pt}%
}{}{}
\usepackage{tikz}
\usetikzlibrary{arrows.meta}
\usepackage[colorlinks=true,linkcolor=black,citecolor=black,urlcolor=black]{hyperref}
\hypersetup{pdftitle={Solving PDEs on spaces of probability measures: HJB equations and mean field game master equations},pdfauthor={Xianjin Yang}}
\newcommand{\R}{\mathbb R}
\newcommand{\T}{\mathbb T}

\newcommand{\Ptwo}{\mathcal P_2}
\newcommand{\Om}{\Omega}
\newcommand{\dd}{\,\mathrm d}
\newcommand{\Dm}{D_m}
\newcommand{\grad}{\nabla}
\DeclareMathOperator{\Tr}{Tr}
\DeclareMathOperator{\divg}{div}

\AtBeginDocument{%
  \setlength{\abovedisplayskip}{8pt plus 2pt minus 2pt}%
  \setlength{\belowdisplayskip}{8pt plus 2pt minus 2pt}%
  \setlength{\abovedisplayshortskip}{3pt plus 1pt}%
  \setlength{\belowdisplayshortskip}{5pt plus 1pt minus 1pt}%
  \setlength{\jot}{2pt}%
}

\newlength{\figurepanelwidth}
\newlength{\figurepanelgap}
\title{\bf Solving PDEs on Spaces of Probability Measures: Applications to HJB and Mean Field Game Master Equations}
\author{Xianjin Yang\thanks{Correspondence to: \href{mailto:yangxianjin@cuhk.edu.cn}{yangxianjin@cuhk.edu.cn}.}\\\small The Chinese University of Hong Kong, Shenzhen\\\small Shenzhen, China}
\date{}
\newcommand{\subpanel}[3][0.32]{\begin{subfigure}[t]{#1\textwidth}\includegraphics[width=\textwidth]{figures/panels/#2.pdf}\caption{#3}\end{subfigure}}

\begin{document}
\maketitle
\begin{abstract}
We develop a Gaussian process (GP) method for numerically solving
time-dependent partial differential equations (PDEs) on spaces of
probability measures, with a focus on Hamilton--Jacobi--Bellman
(HJB) equations arising in mean field control (MFC) and master
equations arising in mean field games (MFGs). These equations are
challenging to solve numerically because their value functions are
defined on an infinite-dimensional space of probability measures.
Some existing approaches reduce them to high-dimensional PDEs by
discretizing the state space or representing probability measures
through finitely many features.
Here, we propose to approximate the value functions at each fixed
time by the posterior means of zero-mean GPs defined directly on
the space of probability measures for HJB equations and on the
space of state-measure pairs for MFG master equations.
Rather than using finite-dimensional features to formulate PDEs in
feature coordinates, we use them only in the GP covariance kernels
to measure the similarity between probability measures. The GPs
are conditioned on the  solution values at selected
collocation points. These values are determined by enforcing the
 PDEs at the collocation points, which yields a closed
system of ordinary differential equations (ODEs). We integrate
this system backward in time from the terminal data with standard
ODE solvers, so no collocation in time is needed and the time step
can be chosen adaptively. The resulting approximations can be
evaluated at new states and measures without solving the original
equations again.
We demonstrate the method on an HJB equation from MFC and on two
MFG master equations, one with common noise and one for a displacement-monotone MFG.
\end{abstract}

% BEGIN MANUSCRIPT BLOCK: sections/introduction.tex
% Required in the preamble: \usepackage{amsmath,amssymb}

\section{Introduction}
\label{sec:introduction}

Many problems involving large populations lead to partial differential equations (PDEs) whose unknown functions take a probability measure as an input, with this measure representing the population distribution. Typical examples are evolution equations of the forms
\begin{equation}
	\begin{aligned}
	\partial_t V(t,m) &=\mathcal{A}^V_t[V(t,\cdot)](m), \quad \forall (t,m)\in[0,T)\times\Ptwo(\Omega),
	\\  V(T,m)&=G_V(m), \quad \forall m\in\Ptwo(\Omega),
	\end{aligned}
	\label{eq:general}
\end{equation}
or, when the unknown also depends on a state variable,
\begin{equation}
	\begin{aligned}
	\partial_t U(t,x,m)&=\mathcal{A}^U_t[U(t,\cdot,\cdot)](x,m), \quad \forall (t,x,m)\in[0,T)\times\Omega\times\Ptwo(\Omega),\\
    U(T,x,m)&=G_U(x,m), \quad \forall (x,m)\in\Omega\times\Ptwo(\Omega).
	\end{aligned}
	\label{eq:general-state-measure}
\end{equation}
Here $T>0$ is the terminal time, $x\in\Omega$, and $m\in\Ptwo(\Omega)$, where
$\Omega=\mathbb{T}^d$ or $\mathbb{R}^d$ and $\Ptwo(\Omega)$ denotes
the space of probability measures on $\Omega$ with finite second
moment. The terminal data $G_V$ and $G_U$ are prescribed. The operators $\mathcal{A}^V_t$ and $\mathcal{A}^U_t$ may be nonlinear and involve derivatives of $V$ and $U$ with respect to $m$, respectively. The operator $\mathcal{A}^U_t$ may also involve spatial derivatives of $U$ and mixed derivatives with respect to $x$ and $m$. PDEs on spaces of probability measures arise in several areas, including the analysis of interacting particle systems~\cite{BuckdahnLiPengRainer,ChassagneuxSzpruchTse,DelarueTse}, mean field control (MFC)~\cite{PhamWei2017,PhamWei}, and mean field games (MFGs)~\cite{BensoussanFrehseYam,CarmonaDelarueMaster,CardaliaguetDelarueLasryLions2019}.
In this work, we focus on Hamilton--Jacobi--Bellman (HJB) equations
arising in MFC and master equations arising in MFGs. These equations
characterize, respectively, the optimal cost of controlling a
population and a representative agent's value at equilibrium.

In MFC, a planner chooses a common feedback control for a large
population to minimize a cost that depends on the population
distribution~\cite{BensoussanFrehseYamBook,CarmonaDelarue}.
The corresponding HJB equation takes
the form~\eqref{eq:general}, where the value function $V(t,m)$
represents the minimum expected cost starting from distribution
$m$ at time $t$. Solving the HJB equation for $V$ yields the optimal cost for any initial time and distribution, without repeatedly solving the underlying control problem.

In MFGs, a large population of interacting
agents seeks an equilibrium in which each agent minimizes
an individual cost that depends on the population distribution
\cite{LasryLionsStationary,LasryLionsFiniteHorizon,LasryLions,HuangMalhameCaines,HuangCainesMalhameLQG}.
For a given initial population distribution $m$, the value function of
a representative agent at equilibrium and the population distribution
satisfy a coupled system of HJB and Fokker--Planck (FP) equations.
With common noise, these equations become stochastic PDEs (SPDEs)~\cite{BensoussanFrehseYam,CardaliaguetDelarueLasryLions2019}.
The master equation describes equilibria for all initial distributions
at once. It is a PDE of the
form~\eqref{eq:general-state-measure} for a value function $U(t,x,m)$,
which gives the equilibrium cost of an agent starting from
state $x$ at time $t$, when the population has
distribution $m$ at time $t$
\cite{CarmonaDelarueMaster,CardaliaguetDelarueLasryLions2019,CarmonaDelarue}. Solving the master equation allows us to evaluate the value function for different initial times and population distributions without repeatedly solving the coupled HJB-FP system.

The main challenge in solving~\eqref{eq:general} and~\eqref{eq:general-state-measure} numerically is to approximate a solution that depends on a probability measure as an input variable. Since the space of probability measures is infinite-dimensional, a direct grid-based discretization of the measure variable is impractical. A numerical method must therefore represent the dependence of the solution on the measure and compute the derivatives with respect to the measure required by the PDEs.

Building on the GP method for functional evolution equations developed in~\cite{YangFPDE}, we develop a numerical method for solving~\eqref{eq:general} and~\eqref{eq:general-state-measure}. At each fixed time, we approximate $V(t,\cdot)$ and $U(t,\cdot,\cdot)$ by the posterior means of zero-mean GPs defined on $\Ptwo(\Om)$ and $\Om\times\Ptwo(\Om)$, respectively. We construct the covariance kernels using finite-dimensional feature vectors to measure distances between probability measures. The GP posterior means are constructed from approximate solution values at fixed collocation points. Their spatial and measure derivatives are obtained by differentiating the GP representations. Substituting these representations and their derivatives into the original PDEs at the collocation points yields finite-dimensional ODE systems for the collocation values. Unlike approaches that project the PDEs onto finite-dimensional feature coordinates, we use the features only to construct the covariance kernels and evaluate the original PDEs using the full collocation measures. The resulting ODE systems are integrated backward from the terminal data using standard ODE solvers with adaptive time stepping. Once solved, the GP approximations can be evaluated at new states and measures without further PDE or ODE solves.

% The remainder of this introduction presents the HJB and MFG master equations in Subsections~\ref{sec:intro-hjb} and~\ref{sec:intro-mfg}, reviews related numerical methods in Subsection~\ref{sec:related-methods}, and outlines the rest of the paper in Subsection~\ref{sec:outline}.

\subsection{The HJB equation}
\label{sec:intro-hjb}

We consider a population of $N$ individuals with states in $\Omega$ and initial distribution $m\in\Ptwo(\Omega)$ at time $t$. In mean field control (MFC), a planner seeks to minimize the expected cost of the population by choosing a feedback control applied to all individuals. The feedback $\alpha_s(y)$ specifies the control applied at time $s$ to an individual in state $y$. For each individual $i=1,\ldots,N$, the state $X_s^i\in\Omega$ satisfies the following dynamics on $[t,T]$
\[
\mathrm{d}X_s^i=\alpha_s(X_s^i)\,\mathrm{d}s
+\sqrt{2\nu}\,\mathrm{d}W_s^i
+\sqrt{2\beta}\,\mathrm{d}B_s.
\]
Here $W^1,\ldots,W^N$ and $B$ are mutually independent
$d$-dimensional standard Brownian motions. Each $W^i$
represents the idiosyncratic noise of individual $i$,
whereas $B$ represents the common noise shared by all
individuals. The parameters $\nu,\beta\geq0$ are the
idiosyncratic and common diffusion coefficients, respectively.

The initial states $X_t^1,\ldots,X_t^N$ are independent
and identically distributed according to $m$ and are
independent of the Brownian motions.
Since all individuals follow the same feedback and have
independent idiosyncratic noises, their states are
independent and identically distributed conditional on
the common noise. As $N\to\infty$, their empirical
distribution converges to the conditional law of a
representative state. We therefore describe the
population in the mean-field limit by a representative
agent with state $X$, driven by an individual Brownian
motion $W$ and the common Brownian motion $B$.
Its dynamics on $[t,T]$ are
\begin{equation}
\mathrm{d}X_s=\alpha_s(X_s)\,\mathrm{d}s
+\sqrt{2\nu}\,\mathrm{d}W_s
+\sqrt{2\beta}\,\mathrm{d}B_s.
\label{eq:state-dynamics}
\end{equation}
Let $\mathcal{F}_s^B$ denote the $\sigma$-algebra generated by $B$ up to
time $s$.  The population distribution is given by the conditional law
\[
m_s=\mathcal{L}(X_s\mid\mathcal{F}_s^B),\qquad m_t=m.
\]
Let $F(s,m)$ be the running population cost, $L(s,y,m,a)$ the
individual running cost at state $y$ with control $a\in\mathbb{R}^d$,
and $G(m)$ the terminal cost. The planner's value function is
\begin{equation}
V(t,m)=\inf_\alpha\mathbb{E}\left[
\int_t^T\bigl(L(s,X_s,m_s,\alpha_s(X_s))+F(s,m_s)\bigr)\,\mathrm{d}s
+G(m_T)\right],\qquad X_t\sim m,
\label{eq:HJB_Min_Prob}
\end{equation}
where $X_s$ satisfies~\eqref{eq:state-dynamics}.
The infimum is taken over feedback controls $\alpha_s(y)$ that are
progressively measurable with respect to $(\mathcal{F}_s^B)_s$.
We define the Hamiltonian by
\begin{equation}
	H(t,x,m,p)=\sup_{\alpha\in\mathbb{R}^d}
	\{-\alpha\cdot p-L(t,x,m,\alpha)\}.
	\label{eq:hamiltonian-convention}
\end{equation}
Under suitable regularity assumptions on the cost functions
and $V$, the dynamic programming principle yields the
following HJB equation
\cite{PhamWei2017,BensoussanFrehseYam}
\begin{equation}
	\begin{aligned}
		&\partial_t V(t,m)
		=\int_\Omega\left[H(t,y,m,D_mV(t,m,y))
		-(\nu+\beta)\operatorname{div}_yD_mV(t,m,y)\right]m(\mathrm{d}y)-F(t,m)\\
		&\quad-\beta\iint_{\Omega^2}
		\operatorname{Tr}\bigl[D^2_{mm}V(t,m,y,y')\bigr]
		\,m(\mathrm{d}y)\,m(\mathrm{d}y'),
		\qquad \forall (t,m)\in[0,T)\times\Ptwo(\Omega),\\[2pt]
		&V(T,m)=G(m),\qquad \forall m\in\Ptwo(\Omega).
	\end{aligned}
	\label{eq:hjb}
\end{equation}
Here the measure derivatives are defined by
\begin{equation}
D_mV(t,m,y)=\nabla_y\frac{\delta V}{\delta m}(t,m,y),
\qquad
D^2_{mm}V(t,m,y,y')=\nabla_y\nabla_{y'}^\top
\frac{\delta^2V}{\delta m^2}(t,m,y,y').
\label{eq:intro-measure-derivatives}
\end{equation}
The notation $\delta V/\delta m$ denotes the linear functional derivative
of $V$ with respect to $m$, as discussed in
Appendix~\ref{app:kernel-measure-derivatives}. When $\beta=0$, the common Brownian term is absent
from~\eqref{eq:state-dynamics}. The double integral
in~\eqref{eq:hjb} then vanishes, and the diffusion coefficient in
the single integral becomes $\nu$.
Equation~\eqref{eq:hjb} has the form~\eqref{eq:general}, with $G_V=G$.

\subsection{The MFG master equation}
\label{sec:intro-mfg}

We now consider a mean field game with the same state dynamics
\eqref{eq:state-dynamics} as in the mean field control problem of
Subsection~\ref{sec:intro-hjb}. Here each agent chooses its own
control to minimize its individual cost, whereas in mean field
control a planner chooses a feedback rule to minimize the cost of
the population~\cite{BensoussanFrehseYamBook,CarmonaDelarueLachapelle}. Each agent's cost
depends on the population distribution, but the effect of its own
control on that distribution is negligible in a large population.

In MFGs, a Nash equilibrium can be viewed as a fixed point.
To characterize this fixed point, we first fix a population
flow $(m_s)_{s\in[t,T]}$, adapted to $(\mathcal{F}_s^B)_s$,
with initial distribution $m_t=m\in\Ptwo(\Omega)$. Given this flow, a representative agent
starting at state $x$ at time $t$ seeks to minimize its expected cost:
\begin{equation}
\inf_\alpha\mathbb E_{t,x}\left[
 \int_t^T
 \left(
 L(s,X_s,m_s,\alpha_s(X_s))+F(s,X_s,m_s)
 \right)\mathrm{d}s
 +G(X_T,m_T)
 \right],
 \label{eq:mfg-control-problem}
\end{equation}
where $\mathbb E_{t,x}$ denotes expectation for the state dynamics
started at $x$ at time $t$, and the infimum is over admissible feedback
controls.
Here $F$ and $G$ also depend on the state of the agent, $L+F$ is the
running cost, and $G$ is the terminal cost.

Suppose all agents follow the optimal feedback obtained
from~\eqref{eq:mfg-control-problem}. If the resulting
population flow agrees with the prescribed one, we obtain
a fixed point and hence a Nash equilibrium. That is,
for a representative agent with $X_t\sim m$ following
this feedback, we have
$m_s=\mathcal L(X_s\mid\mathcal F_s^B)$ for $s\in[t,T]$~\cite{CarmonaDelarueLacker}.
Let $u_s$ denote the corresponding value function of
the representative agent. The equilibrium is then
characterized by $(u_s,m_s)$, which satisfies the following
coupled SPDE system~\cite{BensoussanFrehseYam,CardaliaguetDelarueLasryLions2019}
\begin{equation}
 \begin{aligned}
  \dd u_s(x)
  ={}&\bigl[-(\nu+\beta)\Delta_xu_s(x)+H(s,x,m_s,\nabla_xu_s(x))
             -F(s,x,m_s)\\
     &\qquad-\sqrt{2\beta}\,\divg_xZ_s(x)\bigr]\dd s
             +Z_s(x)\cdot\dd B_s,\\
  \dd m_s
  ={}&\bigl[(\nu+\beta)\Delta_xm_s
            +\divg_x\bigl(m_s D_pH(s,x,m_s,\nabla_xu_s)\bigr)\bigr]\dd s
            -\sqrt{2\beta}\,\nabla_xm_s\cdot\dd B_s,\\[2pt]
  m_t={}&m,\qquad u_T(x)=G(x,m_T),\quad \forall x\in\Omega.
 \end{aligned}
 \label{eq:app-stochastic-mfg}
\end{equation}
Here $H$ is the Hamiltonian in~\eqref{eq:hamiltonian-convention}.
The first equation is a backward stochastic HJB equation with unknowns
$u$ and $Z$. At a fixed state $x$, $Z_s(x)$ describes how the value
$u_s(x)$ responds to each component of the common noise.
The second equation describes how the conditional population distribution evolves. We assume that for each initial time $t$ and initial population
distribution $m$, the SPDE system~\eqref{eq:app-stochastic-mfg}
admits a unique adapted solution.
This assumption holds, for example, under suitable hypotheses
that include Lasry--Lions monotonicity~\cite{CardaliaguetDelarueLasryLions2019,CarmonaDelarue}
or displacement monotonicity~\mbox{\cite{GangboMeszarosMouZhang,BansilMeszarosMou}}.

Let $U(t,x,m)$ denote the value function at Nash equilibrium
for an agent starting from state $x$ at time $t$, with
population distribution $m$. The value function $u_s$
in~\eqref{eq:app-stochastic-mfg} is then given by
$u_s(x)=U(s,x,m_s)$. If $U$ is sufficiently smooth,
it satisfies the following master equation
~\cite{BensoussanFrehseYam,CardaliaguetDelarueLasryLions2019,GangboMeszarosMouZhang}
\enlargethispage{\baselineskip}
\begin{equation}
 \setlength{\jot}{1pt}
 \begin{aligned}
  &\partial_tU(t,x,m)
  =H(t,x,m,\nabla_xU(t,x,m))-F(t,x,m)-(\nu+\beta)\Delta_xU(t,x,m)\\
  &\quad+\int_\Omega\bigl[D_mU(t,x,m,y)\cdot D_pH(t,y,m,\nabla_xU(t,y,m))
    -(\nu+\beta)\operatorname{div}_yD_mU(t,x,m,y)\bigr]\,m(\mathrm{d}y)\\
  &\quad-2\beta\int_\Omega\operatorname{div}_xD_mU(t,x,m,y)\,m(\mathrm{d}y)\\
  &\quad-\beta\iint_{\Omega^2}\operatorname{Tr}\bigl[D^2_{mm}U(t,x,m,y,y')\bigr]
    \,m(\mathrm{d}y)\,m(\mathrm{d}y'),
    \qquad \forall (t,x,m)\in[0,T)\times\Omega\times\Ptwo(\Omega),\\[2pt]
  &U(T,x,m)=G(x,m),\qquad \forall (x,m)\in\Omega\times\Ptwo(\Omega).
 \end{aligned}
 \label{eq:mfg}
\end{equation}
For each fixed $(t,x)$, the measure derivatives are defined as
in~\eqref{eq:intro-measure-derivatives}.
Equation~\eqref{eq:mfg} has the form~\eqref{eq:general-state-measure},
with $G_U=G$. We refer the reader to Appendix~\ref{app:master-derivation}
for the derivation of the master equation~\eqref{eq:mfg} from the
SPDE system~\eqref{eq:app-stochastic-mfg}.

\subsection{Related numerical methods and our contributions}
\label{sec:related-methods}

Many numerical methods have been developed for MFC problems and MFGs, as reviewed in~\cite{AchdouLauriere,LauriereNumerical,CarmonaLauriereDeep}. These methods can be broadly classified according to the mathematical structure of the problems they address. The first class seeks to compute an optimal control or Nash equilibrium for a given initial population distribution, generally requiring a separate computation for each distribution. The second class aims to approximate the value functions $V(t,m)$ and $U(t,x,m)$ as functions of the population distribution by solving the HJB equation on the space of probability measures for MFC or the master equation for MFGs.

Within the first class, one approach for problems without common noise
is to use finite differences to discretize the coupled
HJB and FP both in MFC~\cite{AchdouLauriereMFC,AchdouLauriere}
and in MFGs~\cite{AchdouCapuzzo,AchdouCamilliCapuzzo}.
For MFGs, the resulting discretized nonlinear system can be solved by Newton
iteration~\cite{AchdouPerez,AchdouLauriere}. Other approaches exploit the variational structure of MFGs through
{\color{black}\hypersetup{citecolor=black}primal-dual methods~{\color{black}\hypersetup{citecolor=black}\cite{BricenoTimeDependent,LiuJacobsLi,BricenoKaliseSilva}},
augmented Lagrangian methods~\cite{AugmentedLagrangianMFG,FuLiuOsherLi},
and splitting methods~{\color{black}\hypersetup{citecolor=black}\cite{BricenoSilvaYang}}}.
For MFGs without a variational formulation, monotonicity of the coupled equations motivates
{\color{black}\hypersetup{citecolor=black}monotone flow methods~\cite{AlmullaFerreiraGomes,GomesYangHRF,YanYangZhangFlow}
and operator splitting methods~\cite{LiuNurbekyanSplitting,NurbekyanLiuChow}}.

Besides finite differences, discretizations for MFG systems include
semi-Lagrangian schemes~\cite{CarliniSilvaFirstOrder,CarliniSilva} and
finite element methods based on weak
formulations~\cite{OsborneSmearsTimeDependent,FuLiuOsherLi}.

Neural networks provide a mesh-free alternative to
grid-based methods. These methods differ in what they parameterize
and how they construct the training objectives. In MFC, one approach
in~\cite{CarmonaLauriereNumerics} parameterizes the feedback control
and trains the network by minimizing the planner's cost, estimated
through Monte Carlo simulations of particle trajectories. The method
in~\cite{ZhouOsherLiScoreMFC} instead parameterizes the velocity
field of a probability-flow ODE. It evolves particles together with
the density and its score functions. This allows the original MFC
cost, including density-dependent terms, to be evaluated along the
trajectories and minimized over the network parameters. In MFGs,
the method in~\cite{NeuralPotentialMFG} parameterizes the value
function and minimizes the objective functional of the corresponding
variational problem, with penalties for
violations of the HJB equation and its terminal condition.
The primal-dual formulation in~\cite{LinEtAlAPAC} leads to a
saddle-point problem in which separate neural networks for the
value function and the population transport map are trained
alternately.

Another mesh-free approach models the value function
and population density of an MFG as GPs 
and approximates them through joint maximum a posteriori estimation~{\color{black}\hypersetup{citecolor=black}\cite{MouYangZhou,MengYangSparse}}. The likelihood is constructed by enforcing
the coupled HJB-FP equations at a finite set of
collocation points. Using the representer theorem~\cite{OwhadiScovel2019}, the
resulting problem is reduced to a finite-dimensional nonlinear
optimization problem, which is solved by Gauss--Newton
iterations~{\color{black}\hypersetup{citecolor=black}\cite{MouYangZhou,MengYangSparse}}.
The Gauss--Newton method jointly solves a large nonlinear
system for the value function and population density,
requiring large linear system solves at each iteration.
A related approach combines {\color{black}\hypersetup{citecolor=black}policy iteration
with GPs~\cite{GPPolicyIteration}}, replacing the joint solve with a sequence of
separate linear HJB and FP subproblems.
This reduces computational cost, although its convergence
may depend on the viscosity coefficient~\cite{GPPolicyIteration}. 

Instead of solving the coupled PDEs directly, one can work with the
underlying stochastic control problems.
{\color{black}\hypersetup{citecolor=black}We refer the reader
to~\cite{CarmonaDelarue,CarmonaDelarue2015,ChassagneuxCrisanDelarue,AngiuliEtAl2019}
for probabilistic approaches to MFC and MFGs. For MFGs with common noise,
the coupled HJB-FP system is stochastic~\cite{BensoussanFrehseYam,CardaliaguetDelarueLasryLions2019}.}
For translation-invariant MFGs with additive common noise,
the stochastic HJB-FP system can be reduced to a
deterministic one~{\color{black}\hypersetup{citecolor=black}\cite{LackerWebster}},
as illustrated in Appendix~\ref{app:translation-invariance}.

The methods reviewed above generally require a separate
computation for each initial population distribution.
In contrast, the HJB and master equations defined on
spaces of probability measures characterize the value
functions for all initial distributions.
Methods of the second class seek to solve these equations
directly, avoiding separate computations for different
initial distributions. \textcolor{black}{When the state space is continuous,
a key numerical difficulty is that the unknown function is defined on an
infinite-dimensional domain, as one of its arguments is a probability measure.}
When the state space is finite, the space of probability
measures can be identified with a finite-dimensional probability simplex.
The HJB and master equations are therefore finite-dimensional PDEs
on this simplex.
Finite-difference methods have been developed for
Hamilton--Jacobi equations on the Wasserstein space over
finite graphs~\cite{CuiDangMou}. Neural network
methods have also been developed for finite-state MFG master
equations~\cite{CohenLauriereZell}.

For continuous state spaces, one approach is to approximate
the state space by finitely many states~\cite{BertucciCecchin}.
However, the dimension of the resulting PDE increases
with the number of states. Another approach is to approximate the value function
by a neural network that takes the population distribution
as input. The main challenge is to construct a finite-dimensional
representation of the probability measure as the network input.
In~\cite{MeanFieldNetworks}, the authors propose two
representations. The first uses the probability masses
in fixed spatial bins, while the second uses integrals
of learned feature functions against the measure.
These representations are used to solve McKean--Vlasov
control problems~\cite{PhamWarin}.
In~\cite{AchdouLasryLions},
the authors use a semi-Lagrangian scheme to discretize the MFG master
equation and approximate the value function using neural networks.

Solving PDEs on spaces of probability measures is similar
to solving functional PDEs, as both involve approximating functions
on infinite-dimensional spaces.
\textcolor{black}{Examples of functional PDEs include the flow equations
of the functional renormalization group (FRG).} Some FRG flows are defined on a lattice, where the
function is represented by its values at lattice sites~\cite{DupuisSengupta2008}.
The corresponding functional PDE can therefore be treated
as a high-dimensional PDE in these function values
~\cite{YokotaLatticeFRG}. For functions defined on continuous domains, another approach
is to project the input function onto finitely many basis
functions~\cite{Venturi2018,VenturiDektor}. This transforms the
functional PDE into a high-dimensional PDE in the
projection coefficients, which is then solved using
a physics-informed neural network~\cite{MiyagawaYokota}. A different perspective is taken in~\cite{YangFPDE}, where the
unknown functional is modeled as a GP directly on the space of
input functions. Finite-dimensional features of the inputs are
used only inside the covariance kernel, to measure the similarity
between input functions, rather than to reduce the functional PDE
to a PDE in projection coefficients. The functional is
approximated by the GP posterior mean, and the values on which
the GP is conditioned are determined by the PDE through
a closed system of ODEs. This system can be solved with standard
ODE integrators rather than by minimizing a PDE-residual loss.

Our work builds on the {\color{black}\hypersetup{citecolor=black}GP framework in~\cite{YangFPDE}}, but the HJB and MFG equations considered here introduce additional mathematical structures. First, unlike the functionals considered in~\cite{YangFPDE}, the MFG master solution depends on both an individual state $x$ and a population measure $m$.
{\color{black}\hypersetup{linkcolor=black}When the numbers
of spatial points and collocation measures are large, the size of the
covariance matrix makes it expensive to compute the coefficients of the
GP posterior mean at each time step. To reduce this cost, we choose a
separable kernel and take the Cartesian product of the spatial points
and measures as the collocation set. With these choices, the GP covariance
matrix at the collocation points is the Kronecker product of two smaller
covariance matrices, one for the measures and one for the spatial points.
We use these two matrices to compute the coefficients of the posterior
mean without forming the full matrix (see Subsection~\ref{subsec:kronecker}).}
Second, these equations require derivatives with respect to probability measures, rather than functional derivatives with respect to field configurations as in~\cite{YangFPDE}. To handle these derivatives, we construct a GP on the measure space by composing a finite-dimensional GP with a smooth \textcolor{black}{feature} encoding map. This representation allows the first- and higher-order measure derivatives, as well as mixed state-measure derivatives, to be computed explicitly through the chain rule. As in~\cite{YangFPDE},
we use finite-dimensional features to construct the covariance kernel
rather than to reformulate the PDEs in feature coordinates.
The integrals with respect to the population distribution
are evaluated using the original collocation measures rather than
their finite-dimensional feature representations.

A related neural network approach represents probability
measures by integrals of learned feature functions and approximates
the solution of the MFG master equation by minimizing a residual
loss~\cite{WangLiuLiang}. \textcolor{black}{In contrast, we
prescribe the feature functions and approximate the solution at each
fixed time by the GP posterior mean. Instead of minimizing a residual
loss, we impose the PDE at the collocation points and solve the resulting
system of ODEs backward in time for the approximate solution values at
these points.}
\textcolor{black}{This formulation has two advantages.
First, since we do not collocate in time, we need fewer collocation
points for the GP. For example, in an MFG with $N_x$ spatial points
and $N_m$ measures, we use $N_xN_m$ points instead of the
$N_tN_xN_m$ points on a product grid with $N_t$ time points.
\textcolor{black}{Second, the ODE solver can choose its step sizes adaptively to control the local error.}
By taking small steps only where needed and larger steps
elsewhere, the solver can reduce the number of evaluations of the
right-hand side.}

\subsection{Outline}
\label{sec:outline}
The rest of the paper is organized as follows.
Section~\ref{sec:framework} develops the GP framework
and applies it to MFG master equations and HJB equations
in Subsections~\ref{sec:mfg-solver} and~\ref{sec:hjb-solver},
respectively. Section~\ref{sec:numerics} presents the
numerical experiments, followed by the conclusions. Appendix~\ref{app:master-derivation} derives the MFG
master equation with common noise.
Appendix~\ref{app:kernel-measure-derivatives} derives the
measure derivatives of the GP approximation.
Appendix~\ref{app:translation-invariance} shows how
translation invariance reduces the stochastic HJB-FP
system to a deterministic one, which is used to compute
the reference solutions in Subsection~\ref{sec:example-common}.
Appendix~\ref{app:displacement-monotonicity} verifies the
monotonicity properties of the costs in
Subsection~\ref{sec:example-displacement}.

\section{A GP method for PDEs on spaces of probability measures}
\label{sec:framework}
In this section, we develop a general GP framework for
solving~\eqref{eq:general-state-measure}. The method
for~\eqref{eq:general} is analogous, with collocation only in the measure
variable $m$ and no spatial collocation in $x$.   
In Subsection~\ref{sec:encoding}, we use the GP posterior
mean to approximate $U(t,\cdot,\cdot)$ in terms of its unknown values
at a finite set of collocation points. In Subsection~\ref{sec:finite-evolution},
we use this approximation to evaluate the right-hand side
of~\eqref{eq:general-state-measure} at the collocation points and obtain a
closed system of ODEs for the approximate solution values.
In
Subsection~\ref{subsec:kernel-choice}, \textcolor{black}{we discuss how
to choose covariance kernels to define GP priors on spaces of probability
measures and to reduce the cost of computing the posterior mean.} In
Subsections~\ref{sec:mfg-solver} and~\ref{sec:hjb-solver}, we apply
the framework to the MFG master equation and the HJB equation,
which are concrete instances of~\eqref{eq:general-state-measure}
and~\eqref{eq:general}, respectively.

\subsection{Representing functions on spaces of probability measures}
\label{sec:encoding}

The first step in solving~\eqref{eq:general-state-measure} is to
choose a \textcolor{black}{function space} in which to
approximate $U(t,\cdot,\cdot)$. We use the
reproducing kernel Hilbert space (RKHS) $\mathcal H_K$
associated with a covariance kernel $K$ on $\Om\times\Ptwo(\Om)$.
Given the values of the solution at a finite set of collocation
points, we approximate $U(t,\cdot,\cdot)$ by the element of
$\mathcal H_K$ with minimum norm that matches these values. This
minimum-norm interpolant coincides with the posterior mean of a GP
with covariance kernel $K$ conditioned on the same
values~{\color{black}\hypersetup{citecolor=black}\cite{OwhadiScovel2019}}.

Specifically, let $\xi\sim\mathcal{GP}(0,K)$ be a
zero-mean GP indexed by $(x,m)\in\Om\times\Ptwo(\Om)$,
where $K$ is its covariance kernel.
 \textcolor{black}{Then}, we approximate the solution $U$ of~\eqref{eq:general-state-measure}
at each fixed time $t$ by the posterior mean of a GP
defined on $\Om\times\Ptwo(\Om)$.   Let $S=\{q_i=(x_i,m_i)\}_{i=1}^N
\subset\Om\times\Ptwo(\Om)$ be a fixed set of
collocation points.
\textcolor{black}{Let $Y(t)=(Y_1(t),\ldots,Y_N(t))^\top$,
where $Y_i(t)$ approximates $U(t,q_i)$ for $i=1,\ldots,N$.}
Assume that the collocation points are chosen such that the Gram matrix
$K(S,S)=(K(q_i,q_j))_{i,j=1}^N$ is invertible.
Conditioning $\xi$ on the values $Y(t)$ at $S$
gives the posterior mean
\begin{equation}
\begin{aligned}
\widehat U(t,x,m)
&=\mathbb E\!\left[
\xi(x,m)\,\middle|\,
(\xi(q_i))_{i=1}^N=Y(t)
\right]=K((x,m),S)K(S,S)^{-1}Y(t),
\end{aligned}
\ \forall (x,m)\in\Om\times\Ptwo(\Om).
\label{eq:posterior}
\end{equation}
Here $K((x,m),S)=(K((x,m),q_j))_{j=1}^N$
is a row vector.
Unlike data in standard GP regression, $Y(t)$ is not
given in advance. It is determined by solving the
 PDE at the collocation points as illustrated in
Subsection~\ref{sec:finite-evolution}.
With the kernel and collocation points fixed, the time
dependence in~\eqref{eq:posterior} enters only through
$Y(t)$.

The posterior mean in \eqref{eq:posterior} also admits a variational interpretation.
In the RKHS $\mathcal H_K$, $\widehat U(t,\cdot,\cdot)$ is the
minimum-norm interpolant
\begin{equation}
\widehat U(t,\cdot,\cdot)
=
\operatorname*{arg\,min}_{
\substack{
v\in\mathcal H_K\\
v(q_i)=Y_i(t),\ i=1,\ldots,N
}}
\|v\|_{\mathcal H_K}^2.
\label{eq:min-norm}
\end{equation}
Thus, at each fixed time, the approximation belongs to
the RKHS $\mathcal H_K$ of functions on $\Om\times\Ptwo(\Om)$.
For numerical stability, we replace $K(S,S)^{-1}$
in~\eqref{eq:posterior} by
$(K(S,S)+\epsilon I_N)^{-1}$, with a small
$\epsilon>0$, in the numerical experiments.

\subsection{Enforcing the PDE at collocation points}
\label{sec:finite-evolution}
In the preceding subsection, we chose the RKHS
$\mathcal H_K$ to approximate $U$ and represented
the approximation by the GP posterior mean.
However, this representation depends on the values
$Y(t)$ at the collocation points, which remain to be
determined. We now determine their time evolution
using the PDE~\eqref{eq:general-state-measure}.
At each collocation point $q_i$, we have
\begin{align}
\frac{\dd}{\dd t}U(t,q_i)
=
\mathcal A_t^U[U(t,\cdot,\cdot)](q_i),
\qquad \forall 
(t,i)\in[0,T)\times\{1,\ldots,N\}.
\label{eq:pointwise-eq}
\end{align}
The above equations are not a set of decoupled ODEs for 
$U(t,q_i)$. The right-hand side at $q_i$ generally involves
derivatives of $U$ with respect to $x$ and $m$ at $q_i$, as well as
integrals over $\Om$ against $m_i$ that involve $U$ at other states.
Such quantities cannot be computed from the values
$U(t,q_1),\ldots,U(t,q_N)$ alone.
\textcolor{black}{Thus, we} approximate $U(t,q_i)$ by $Y_i(t)$ and use
the GP posterior mean~\eqref{eq:posterior}
to construct an approximation
$\widehat U(t,\cdot,\cdot)$ of $U(t,\cdot,\cdot)$
in terms of $Y(t)$.
Substituting these approximations into
\eqref{eq:pointwise-eq}, together with the terminal condition, yields
\begin{equation}
\begin{aligned}
\dot Y_i(t)
&=
\mathcal A_t^U[\widehat U(t,\cdot,\cdot)](q_i),
&& \forall (t,i)\in[0,T)\times\{1,\ldots,N\},\\
Y_i(T)
&=
G_U(q_i),
&& \forall i=1,\ldots,N.
\end{aligned}
\label{eq:collocation-ode}
\end{equation}
Since the right-hand side is determined entirely
by $Y(t)$, this defines a system of $N$ ODEs.

The solution of the ODE system~\eqref{eq:collocation-ode},
together with the GP representation $\widehat{U}$, provides an
approximation of $U$ on
$[0,T]\times\Omega\times\Ptwo(\Om)$.
In particular, the approximation $\widehat{U}$ can be evaluated
at new states and measures without further PDE or ODE solves.
In our method, collocation points are required only in the state-measure domain,
so the time variable need not be sampled when constructing the GP
approximation. The resulting ODE system~\eqref{eq:collocation-ode} can be integrated backward
from the terminal data using standard numerical solvers.

\subsection[Choice of covariance kernels]{Choice of covariance kernels}
\label{subsec:kernel-choice}

To apply the GP method above to~\eqref{eq:general} and~\eqref{eq:general-state-measure}, we need to define GP priors on $\mathcal P_2(\Om)$ and $\Om\times\mathcal P_2(\Om)$, respectively. The choice of covariance kernel is important both for representing the dependence on probability measures and for the computational efficiency of the resulting GP approximation. In Subsection~\ref{subsec:feature_selection}, we construct covariance kernels by using finite-dimensional features to measure distances between probability measures. This construction applies to both~\eqref{eq:general} and~\eqref{eq:general-state-measure}. For clarity, we present it for~\eqref{eq:general-state-measure}. The construction for~\eqref{eq:general} follows by omitting the spatial variable $x$. For~\eqref{eq:general-state-measure}, we \textcolor{black}{also} need to select collocation points in both the state space and the probability measure space. {\color{black}\hypersetup{linkcolor=black}With many collocation points,
computing the coefficients of the GP posterior mean is expensive because
we must solve a large linear system for each new $Y(t)$.
In Subsection~\ref{subsec:kronecker}, we show how the choice of kernel
and collocation points can reduce this cost.}

\subsubsection[Feature-based covariance kernels]{Feature-based covariance kernels}
\label{subsec:feature_selection}

\textcolor{black}{The GP representation and the collocation ODE system
introduced above require the choice of a covariance
kernel on $\Om\times\Ptwo(\Om)$.
For an efficient numerical implementation,
this kernel should satisfy several properties.
Besides positive definiteness, it should be
inexpensive to evaluate for different probability
measures and allow efficient computation of
the measure derivatives required by the PDE.}
One possible approach is to compare measures
using the Wasserstein distance~\cite{Villani2009,PeyreCuturi2019}.
However, computing this distance generally
requires solving an optimal transport problem,
and evaluating its derivatives with respect to
the measures can be numerically challenging.

To avoid these difficulties, we instead compare
probability measures through finite-dimensional
feature vectors.
Given $M$ prescribed feature functions
$\psi_1,\ldots,\psi_M$, we define the encoding map
\begin{equation}
w_M(m)
=
\left(
\int_\Om \psi_\ell(y)m(\dd y)
\right)_{\ell=1}^M
\in\mathbb R^M.
\label{eq:encoder}
\end{equation}
We then construct the covariance kernel
\begin{equation}
K((x,m),(x',m'))
=
\kappa\bigl(
(x,w_M(m)),(x',w_M(m'))
\bigr),
\label{eq:feature-kernel}
\end{equation}
where $\kappa$ is a smooth positive definite
kernel on $\Om\times\mathbb R^M$.
When $\Om=\T^d$, we take $\kappa$ periodic in $x$.

This construction preserves positive definiteness
and reduces kernel evaluation to finite-dimensional
computations.
We assume that the feature functions are twice
continuously differentiable and that all required
integrals are finite. We can then use the chain rule to evaluate
the measure derivatives required by the PDE.
For a convex combination of Dirac measures
$m=\sum_{p=1}^P a_p\delta_{y_p}$, where
$a_p\geq0$ and $\sum_{p=1}^P a_p=1$,
the feature vector is computed directly as
$w_M(m)=(\sum_{p=1}^P a_p\psi_\ell(y_p))_{\ell=1}^M$.
Thus, the same construction applies to continuous
and discrete measures.

The choice of feature functions determines which
aspects of a probability measure are captured by
the kernel.
Fourier features provide a general choice, as in
Subsection~\ref{sec:example-common}.
Prior knowledge of the dependence on the measure
can also guide the selection of features.
For example, functions appearing in the costs or
PDE equations can be included directly,
as illustrated in Subsections~\ref{sec:example-hjb}
and~\ref{sec:example-displacement}.
Since distinct measures may have the same feature
vector, we select the collocation points so that
the encoded inputs $(x_i,w_M(m_i))$ are distinct.
When $\kappa$ is  positive definite,
this guarantees the invertibility of the kernel matrix $K(S,S)$.

The feature-based construction of the covariance
kernel also provides an equivalent representation
of the GP prior $\xi$ of $U$.
Let $\gamma\sim\mathcal{GP}(0,\kappa)$ be a GP on
$\Om\times\mathbb R^M$.
Then $\xi(x,m)=\gamma(x,w_M(m))$
defines a GP on $\Om\times\Ptwo(\Om)$ with
covariance kernel $K$ in~\eqref{eq:feature-kernel}.
Thus, the GP prior $\xi$ can be viewed
\textcolor{black}{as a composition of the GP $\gamma$}
on the finite-dimensional space $\Om\times\mathbb R^M$
\textcolor{black}{with the map $(x,m)\mapsto(x,w_M(m))$}.

This representation also extends to the
GP posterior mean.
\textcolor{black}{For each $t$, let $\gamma_t$ denote the posterior
mean of $\gamma$ given that $\gamma(x_i,w_M(m_i))=Y_i(t)$
for every $i=1,\ldots,N$.}
The GP approximation~\eqref{eq:posterior}
can then be expressed as
\begin{equation}
\widehat U(t,x,m)
=
\gamma_t(x,w_M(m)),
\qquad (x,m)\in\Om\times\Ptwo(\Om).
\label{eq:feature-evaluation}
\end{equation}
The time dependence of $\gamma_t$ is determined
by $Y(t)$.
This representation allows the GP approximation
to be evaluated through a finite-dimensional
surrogate and its measure derivatives to be
computed using the chain rule, as detailed in
Subsection~\ref{sec:mfg-solver}.

\subsubsection[Efficient computation of  the GP posterior mean]{Exploiting the Kronecker product structure}
\label{subsec:kronecker}

For equations of the form~\eqref{eq:general-state-measure}, the GP prior
is defined on $\Om\times\Ptwo(\Om)$. With regularization,~\eqref{eq:posterior} becomes
$\widehat U(t,x,m)=K((x,m),S)c(t)$, where
$c(t)=(K(S,S)+\epsilon I_N)^{-1}Y(t)$.
{\color{black}\hypersetup{linkcolor=black}For large $N$,
solving this linear system for each new $Y(t)$ in~\eqref{eq:collocation-ode}
is computationally expensive. To reduce this cost,}
we choose a separable kernel and take $S$ to be a Cartesian product of
spatial points and probability measures. Ordering the points in $S$ by
measure then gives $K(S,S)$ as a Kronecker product of two smaller matrices.

\textcolor{black}{To see how this structure arises, suppose} we sample $N_x$ spatial points $\{x_a\}_{a=1}^{N_x}$ in $\Om$ and
$N_m$ probability measures $\{m_i\}_{i=1}^{N_m}$ in $\Ptwo(\Om)$.
Their Cartesian product gives the collocation set
$S=\{x_a\}_{a=1}^{N_x}\times\{m_i\}_{i=1}^{N_m}$ with $N=N_xN_m$
points.
\textcolor{black}{For} a separable covariance kernel of the form
$K((x,m),(x',m'))=k_x(x,x')k_m(m,m')$,
the spatial and measure covariance matrices
$K_x\in\R^{N_x\times N_x}$ and $K_m\in\R^{N_m\times N_m}$ \textcolor{black}{are given by}
$(K_x)_{ab}=k_x(x_a,x_b)$ and $(K_m)_{ij}=k_m(m_i,m_j)$,
respectively.
\textcolor{black}{If we order} the collocation points
\textcolor{black}{$q_{ia}=(x_a,m_i)$} in $S$ lexicographically by $(i,a)$,
\textcolor{black}{then} the entry of the Gram
matrix $K(S,S)$ corresponding to $q_{ia}$ and $q_{jb}$ is
$K(q_{ia},q_{jb})=(K_m)_{ij}(K_x)_{ab}$.
It follows that ${K(S,S)=K_m\otimes K_x}$.

\textcolor{black}{This structure allows us to compute $c(t)$ efficiently
using $K_m$ and $K_x$ without forming $K(S,S)$. Specifically, we} reshape $c(t)$ and $Y(t)$ into matrices
$\mathbf C(t),\mathbf Y(t)\in\R^{N_m\times N_x}$,
with one row per measure and one column per spatial point.
The regularized linear system $(K_m\otimes K_x+\epsilon I_N)c(t)=Y(t)$
then becomes
\begin{equation}
\label{eq:gp-coefficient-matrix}
K_m\mathbf C(t)K_x^\top+\epsilon\mathbf C(t)
=\mathbf Y(t).
\end{equation}
To solve this equation, we use the eigendecompositions
$K_x=Q_x\Lambda_xQ_x^\top$ and $K_m=Q_m\Lambda_mQ_m^\top$,
where $Q_x$ and $Q_m$ are orthogonal matrices and
$\Lambda_x$ and $\Lambda_m$ are diagonal matrices
with eigenvalues $\lambda_a^x$ and $\lambda_i^m$, respectively.
Multiplying~\eqref{eq:gp-coefficient-matrix} on the left by
$Q_m^\top$ and on the right by $Q_x$ gives
\[
\Lambda_m\mathbf B(t)\Lambda_x+\epsilon\mathbf B(t)
=Q_m^\top\mathbf Y(t)Q_x,
\qquad
\mathbf B(t)=Q_m^\top\mathbf C(t)Q_x.
\]
Since $\Lambda_m$ and $\Lambda_x$ are diagonal, the equation
can be solved entrywise:
\[
\mathbf B_{ia}(t)=
\frac{[Q_m^\top\mathbf Y(t)Q_x]_{ia}}
{\lambda_i^m\lambda_a^x+\epsilon},
\qquad
\mathbf C(t)=Q_m\mathbf B(t)Q_x^\top.
\]
Since $K_x$ and $K_m$ are positive semidefinite,
their eigenvalues are nonnegative. Thus, for $\epsilon>0$,
all denominators are bounded below by $\epsilon$.

The matrices $K_x$ and $K_m$ are fixed in time,
so their eigendecompositions are computed only once,
requiring $\mathcal O(N_x^3+N_m^3)$ operations and
$\mathcal O(N_x^2+N_m^2)$ storage, compared with
$\mathcal O(N^3)$ operations and $\mathcal O(N^2)$
storage for a dense factorization.
For each new $Y(t)$, we compute
$Q_m^\top\mathbf Y(t)Q_x$, perform elementwise
division by $\lambda_i^m\lambda_a^x+\epsilon$,
and recover $\mathbf C(t)=Q_m\mathbf B(t)Q_x^\top$.
The cost of computing the coefficient vector is therefore
$\mathcal O(N_x^2N_m+N_xN_m^2)$,
compared with $\mathcal O(N^2)$ for dense triangular solves.
Neither the full covariance matrix nor its inverse
needs to be formed or stored.

\subsection{Solving MFG master equations}
\label{sec:mfg-solver}

We now apply the GP  framework of
Subsection~\ref{sec:finite-evolution} to solve
the MFG master equation~\eqref{eq:mfg}.
We first select $N$ collocation points
$S=\{q_i=(x_i,m_i)\}_{i=1}^N$ and introduce
$Y_i(t)$ to approximate $U(t,x_i,m_i)$.
We use the
feature-based covariance kernel~\eqref{eq:feature-kernel} of
Subsection~\ref{subsec:feature_selection}. By~\eqref{eq:feature-evaluation},
the GP approximation takes the form $\widehat U(t,x,m)=\gamma_t(x,w_M(m))$.

A particular challenge in solving the MFG master
equation is the evaluation of derivatives with
respect to the measure variable, including
second-order measure derivatives and mixed
state-measure derivatives in the presence of
common noise.
Since $w_M$ is linear in $m$, the chain rule
allows us to compute these derivatives using
ordinary derivatives of $\gamma_t$ and the
feature functions $\psi_\ell$.
Writing $z=w_M(m)$, we obtain
\begin{equation}
\begin{gathered}
\grad_x\widehat U(t,x,m)
=\grad_x\gamma_t(x,z),\quad
\Delta_x\widehat U(t,x,m)
=\Delta_x\gamma_t(x,z),\\[2pt]
\begin{aligned}
D_m\widehat U(t,x,m,y)
&=\sum\nolimits_{\ell=1}^M
\partial_{z_\ell}\gamma_t(x,z)\grad\psi_\ell(y),\\
\divg_xD_m\widehat U(t,x,m,y)
&=\sum\nolimits_{\ell=1}^M
\grad_x\partial_{z_\ell}\gamma_t(x,z)
\cdot\grad\psi_\ell(y),\\
\divg_yD_m\widehat U(t,x,m,y)
&=\sum\nolimits_{\ell=1}^M
\partial_{z_\ell}\gamma_t(x,z)\Delta\psi_\ell(y),\\
\Tr\!\left[
D^2_{mm}\widehat U(t,x,m,y,y')
\right]
&=\sum\nolimits_{\ell,r=1}^M
\partial_{z_\ell z_r}\gamma_t(x,z)
\grad\psi_\ell(y)\cdot\grad\psi_r(y').
\end{aligned}
\end{gathered}
\label{eq:mfg-measure-derivative}
\end{equation}
The derivation of these identities is given in
Appendix~\ref{app:kernel-measure-derivatives}.

Substituting the GP approximation $\widehat{U}$ and its derivatives
into the MFG master equation \eqref{eq:mfg} at the collocation
points, together with the terminal condition,
yields the following ODE system:
\begin{equation}
\begin{aligned}
\dot Y_i(t)
={}&
H\bigl(t,x_i,m_i,
\grad_x\widehat U(t,x_i,m_i)\bigr)
-F(t,x_i,m_i)
-(\nu+\beta)\Delta_x\widehat U(t,x_i,m_i)
\\
&+\int_\Om
D_m\widehat U(t,x_i,m_i,y)\cdot
D_pH\bigl(t,y,m_i,
\grad_x\widehat U(t,y,m_i)\bigr)
\,m_i(\dd y)
\\
&-(\nu+\beta)
\int_\Om
\divg_yD_m\widehat U(t,x_i,m_i,y)
\,m_i(\dd y)
\\
&-\beta
\iint_{\Om^2}
\Tr\!\left[
D^2_{mm}\widehat U(t,x_i,m_i,y,y')
\right]
\,m_i(\dd y)m_i(\dd y')
\\
&-2\beta
\int_\Om
\divg_xD_m\widehat U(t,x_i,m_i,y)
\,m_i(\dd y),
\qquad
\forall (t,i)\in[0,T)\times\{1,\ldots,N\},
\\
Y_i(T)
={}&G(x_i,m_i),
\qquad
\forall i\in\{1,\ldots,N\}.
\end{aligned}
\label{eq:mfg-sample-ode}
\end{equation}
The  ODE system \eqref{eq:mfg-sample-ode} can be integrated
backward from the terminal data using
standard ODE solvers with adaptive time stepping.

% END MANUSCRIPT BLOCK: sections/mfg_solver.tex
% BEGIN MANUSCRIPT BLOCK: sections/hjb_solver.tex

\subsection{Solving HJB equations}
\label{sec:hjb-solver}

We now apply the GP  framework of
Subsection~\ref{sec:finite-evolution} to solve
the HJB equation~\eqref{eq:hjb}.
Unlike the MFG master equation, the value function
$V$ depends only on time $t$ and the population
measure $m$, without the state variable $x$.
We therefore select $N_m$ collocation measures
$S=\{m_i\}_{i=1}^{N_m}$ and introduce
$Y_i(t)$ to approximate $V(t,m_i)$.

As in the general framework, we consider a
zero-mean GP prior $\xi$ on $\Ptwo(\Om)$
with covariance kernel $K$.
We choose $K$ using the feature-based construction
of Subsection~\ref{subsec:feature_selection},
without the state variable $x$:
\[
K(m,m')
=
\kappa(w_M(m),w_M(m')),
\]
where $\kappa$ is a smooth positive definite
kernel on $\mathbb R^M$.
Equivalently, the GP prior $\xi$ can be represented as
$\xi(m)=\gamma(w_M(m))$, where
$\gamma\sim\mathcal{GP}(0,\kappa)$.
Conditioning on the collocation values $Y(t)$
gives the GP approximation
\begin{equation}
\widehat V(t,m)
=
\gamma_t(w_M(m)),
\label{eq:hjb-reconstruction}
\end{equation}
\textcolor{black}{where, for any $z\in\mathbb R^M$,}
\begin{equation}
\gamma_t(z)
=
\mathbb E\!\left[
\gamma(z)\,\middle|\,
(\gamma(w_M(m_i)))_{i=1}^{N_m}=Y(t)
\right].
\label{eq:hjb-posterior-mean}
\end{equation}

As in the MFG case, the measure derivatives
of $\widehat V$ can be computed using the
chain rule.
They follow from~\eqref{eq:mfg-measure-derivative}
by omitting the state argument of $\gamma_t$.
Substituting the GP approximation and its
derivatives into the HJB equation~\eqref{eq:hjb}
at the collocation measures, together with
the terminal condition, yields the following
ODE system:
\begin{equation}
\begin{aligned}
\dot Y_i(t)
={}&
\int_\Om
H\bigl(
t,y,m_i,D_m\widehat V(t,m_i,y)
\bigr)\,m_i(\dd y)
-F(t,m_i)-(\nu+\beta)
\int_\Om
\divg_yD_m\widehat V(t,m_i,y)
\,m_i(\dd y)
\\
&-\beta
\iint_{\Om^2}
\Tr\!\left[
D^2_{mm}\widehat V(t,m_i,y,y')
\right]
\,m_i(\dd y)m_i(\dd y'),\hspace{1em}
\forall (t,i)\in[0,T)\times\{1,\ldots,N_m\},
\\
Y_i(T)
={}&G(m_i),
\qquad
\forall i\in\{1,\ldots,N_m\}.
\end{aligned}
\label{eq:hjb-ode}
\end{equation}
As in the MFG case, the ODE system~\eqref{eq:hjb-ode}
can be integrated backward from the terminal data
using standard ODE solvers with adaptive time stepping.
In contrast to \eqref{eq:mfg-sample-ode}, however, the system involves
only $N_m$ unknowns associated with the collocation
measures, without requiring collocation in the
state variable.

A key aspect of our approach is that the feature vectors are used
only to construct the covariance kernel of the GP approximation, not
to reformulate the PDE in finite-dimensional feature coordinates.
Although the GP approximation depends on the measure only through
its feature vector, the right-hand sides
of~\eqref{eq:mfg-sample-ode} and~\eqref{eq:hjb-ode} are evaluated at
the collocation measures themselves. They involve integrals against
$m_i$ and the Hamiltonian and cost functions evaluated at $m_i$,
which cannot in general be computed accurately from
the feature vectors alone.

% BEGIN MANUSCRIPT BLOCK: sections/numerics.tex
\section{Numerical experiments}
\label{sec:numerics}

In this section, we present three numerical experiments
to evaluate the proposed GP method.{\hypersetup{linkcolor=black,urlcolor=black}%
\renewcommand{\thefootnote}{\textcolor{black}{\arabic{footnote}}}%
\footnote{\textcolor{black}{The Python code for all three experiments is available at
\url{https://github.com/yangx0e/GPPDEsOfMeasures}.}}}
We first consider a linear-quadratic HJB equation
with an explicit solution in
Subsection~\ref{sec:example-hjb}.
We investigate how the approximation accuracy
depends on the number of collocation measures
and examine the generalization of the GP approximation
to probability measures drawn from distributions other than those
used to generate the collocation measures.

We then consider two MFG master equations.
Subsection~\ref{sec:example-common} studies
an MFG on a one-dimensional state space
with common noise under the Lasry--Lions
monotonicity condition, while
Subsection~\ref{sec:example-displacement}
considers a displacement-monotone MFG
on a two-dimensional state space without common noise.
Since explicit solutions are not available,
we compare the GP approximations with numerical
references obtained by solving the
corresponding coupled HJB-FP systems.

\subsection{A linear-quadratic HJB equation}
\label{sec:example-hjb}
We first consider a linear-quadratic HJB equation on $\Ptwo(\R)$ with an
explicit solution.
We take $T=1$ and $\nu=0.1$ and solve
\begin{equation}
	\begin{aligned}
		\partial_t V(t,m)
		&=-\nu\int_\R\partial_y\Dm V(t,m,y)\,m(\dd y)
		+\frac12\int_\R|\Dm V(t,m,y)|^2\,m(\dd y)\\
		&\quad-\frac12\int_\R y^2\,m(\dd y)
		-\frac12\left(\int_\R y\,m(\dd y)\right)^2,
		\qquad \forall (t,m)\in[0,T)\times\Ptwo(\R),\\[2pt]
		V(T,m)&=0,\qquad \forall m\in\Ptwo(\R).
	\end{aligned}
	\label{eq:example-hjb-pde}
\end{equation}
The HJB equation~\eqref{eq:example-hjb-pde}
admits the explicit solution 
\begin{equation}
	\begin{aligned}
	V(t,m)={}&\left[\frac{\tanh(\sqrt{2}(T-t))}{\sqrt{2}}
	-\frac{\tanh(T-t)}{2}\right]
	\left(\int_\R y\,m(\dd y)\right)^2\\
	&+\frac{\tanh(T-t)}{2}\int_\R y^2\,m(\dd y)
	+\nu\log\cosh(T-t),\quad \forall (t,m)\in[0,T]\times\Ptwo(\R).
	\end{aligned}
	\label{eq:lq-hjb-exact}
\end{equation}
Note that the running cost
in~\eqref{eq:example-hjb-pde} depends on the measure only
through its first two moments. We incorporate this prior
knowledge into the GP covariance kernel by choosing
$\psi_1(y)=y$ and $\psi_2(y)=y^2$ as the feature functions
in~\eqref{eq:encoder}. This gives the encoding map
\[
	w_2(m)=\left(\int_\R y\,m(\dd y),\ \int_\R y^2\,m(\dd y)\right).
\]

To construct the collocation set, we sample
$N_m$ Gaussian measures
$S=\{m_i\}_{i=1}^{N_m}$, where
$m_i=\mathcal N(\mu_i,\sigma_i^2)$.
The means $\mu_i$ and standard deviations
$\sigma_i$ are sampled independently and uniformly
from $[-1,1]$ and $[0,1]$, respectively.

With this choice of feature functions, we characterize the
similarity between probability measures through the proximity
of their first two moments. Accordingly, we choose the covariance
kernel $K(m,m')=\kappa(w_2(m),w_2(m'))$, where $\kappa$ is the
squared-exponential covariance kernel
\begin{equation}
 \kappa(z,z')=\exp\!\left(-\frac12\|z-z'\|_2^2\right).
 \label{eq:lq-hjb-kernel}
\end{equation}
For two Gaussian measures $m_{\mu,\sigma}$ and
$m_{\mu',\sigma'}$, the corresponding feature vectors are
\[
 z=(\mu,\mu^2+\sigma^2),\qquad
 z'=(\mu',(\mu')^2+(\sigma')^2).
\]
The covariance kernel on these measures is therefore given by
\[
 K(m_{\mu,\sigma},m_{\mu',\sigma'})
 =\exp\!\left(
 -\frac12\left[
 (\mu-\mu')^2
 +(\mu^2+\sigma^2-(\mu')^2-(\sigma')^2)^2
 \right]\right).
\]
For numerical stability, we set the regularization parameter
$\epsilon$ discussed in Subsection~\ref{sec:encoding} to $10^{-10}$.

Applying the method of Subsection~\ref{sec:hjb-solver}
to~\eqref{eq:example-hjb-pde} gives a system of $N_m$ ODEs of the
form~\eqref{eq:hjb-ode}.
All measure integrals in this system are evaluated analytically.
We solve it backward from $Y(T)=0$
with SciPy's \texttt{solve\_ivp}~\cite{SciPy}, using the DOP853 method
with relative and absolute tolerances $10^{-9}$ and $10^{-11}$,
respectively.

We first examine how the accuracy of the GP approximation
depends on the number of collocation measures $N_m$.
For each $N_m$, let $V^\dagger$ denote the corresponding
GP approximation, and let $V^*$ denote the exact
solution~\eqref{eq:lq-hjb-exact}. Next, for each value of $N_m$, we evaluate the error
of $V^\dagger$ on the same set of 1024 Gaussian test
measures $\{m_j^{\mathrm{test}}\}_{j=1}^{1024}$. 
These test measures are generated independently
using the same sampling rule as the collocation
measures but are not used in solving the ODE
system~\eqref{eq:hjb-ode}.
For each test measure, we compare the approximate and exact
solutions at eight time points $t_k=k/8$, $k=0,\ldots,7$.
We quantify the accuracy over all test measures and time
points using the relative $L^2$ error and the maximum
absolute error:
\begin{equation}
 \begin{aligned}
 E_{\mathrm{rel}}&=
 \left(
 \frac{\sum_{i,k}|V^\dagger(t_k,m_i^{\mathrm{test}})
 -V^*(t_k,m_i^{\mathrm{test}})|^2}
 {\sum_{i,k}|V^*(t_k,m_i^{\mathrm{test}})|^2}
 \right)^{1/2},\\
 E_{\max}&=\max_{i,k}|V^\dagger(t_k,m_i^{\mathrm{test}})
 -V^*(t_k,m_i^{\mathrm{test}})|.
 \end{aligned}
 \label{eq:hjb-differences}
\end{equation}
Table~\ref{tab:lq-hjb-differences} reports the errors for
different numbers of collocation measures. Both error
metrics show a consistent improvement in accuracy as
$N_m$ increases. In particular, the relative error
decreases from $2.78\times10^{-3}$ with 32 collocation measures
to $1.62\times10^{-6}$ with 512 collocation measures.

\begin{table}[!htb]
	\centering
\caption{
Errors of the GP approximation $V^\dagger$
for the linear-quadratic HJB equation as the
number of collocation measures $N_m$ increases.}
	\label{tab:lq-hjb-differences}
	\begin{tabular}{rrr}
		\toprule
		Collocation measures $N_m$ & Relative error & Maximum absolute error \\
		\midrule
		32  & $2.78\times10^{-3}$ & $6.99\times10^{-3}$ \\
		64  & $1.52\times10^{-4}$ & $1.15\times10^{-3}$ \\
		128 & $3.58\times10^{-5}$ & $3.78\times10^{-4}$ \\
		256 & $4.63\times10^{-6}$ & $3.73\times10^{-5}$ \\
		512 & $1.62\times10^{-6}$ & $3.34\times10^{-6}$ \\
		\bottomrule
	\end{tabular}
\end{table}

\begin{figure}[!htbp]
	\centering
	\subpanel{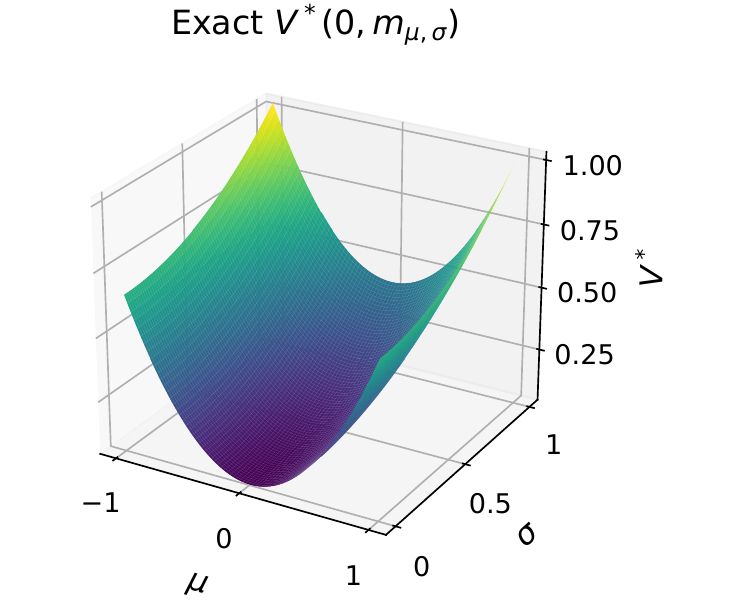}{Exact $V^*(0,m_{\mu,\sigma})$.}\hfill
	\subpanel{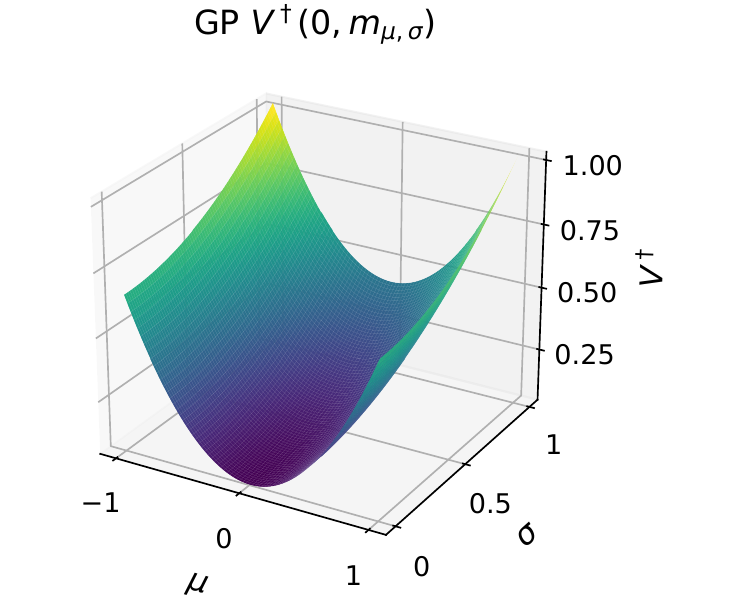}{GP $V^\dagger$, $N_m=512$.}\hfill
	\subpanel{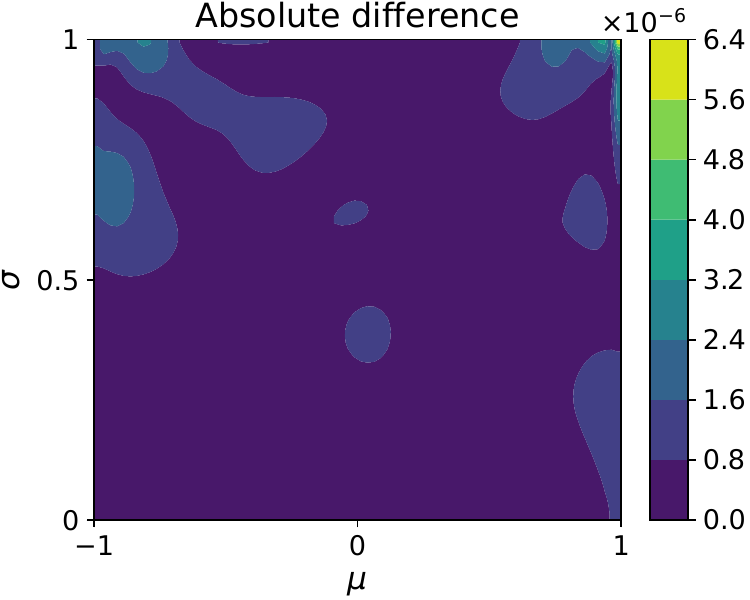}{Absolute error.}
	\caption{Linear-quadratic HJB on Gaussian measures at $t=0$.
		The last panel shows $|V^\dagger-V^*|$. All panels
		use an $80\times80$ grid of $(\mu,\sigma)$ in $[-1,1]\times[0,1]$.}
	\label{fig:lq-hjb-values}
\end{figure}

\Needspace{4\baselineskip}
To examine the generalization error of the GP
approximation over the parameter domain used
to generate the collocation measures,
Figure~\ref{fig:lq-hjb-values} compares
$V^\dagger(0,m_{\mu,\sigma})$ with the exact solution
$V^*(0,m_{\mu,\sigma})$ for
$(\mu,\sigma)\in[-1,1]\times[0,1]$,
using $N_m=512$ collocation measures.
The maximum absolute error shown in the figure
is approximately $6.1\times10^{-6}$.

% END MANUSCRIPT BLOCK: figures/compact/hjb-inputs.tex

The preceding experiments assess the accuracy of
$V^\dagger$ on Gaussian measures, the same family
used for collocation. Since the GP approximation
is defined on $\Ptwo(\R)$, we next examine its
accuracy on a different family of probability
measures. Specifically, we consider uniform measures
of the form
\[
m=\operatorname{Unif}
[\mu-\sqrt{3}\sigma,\mu+\sqrt{3}\sigma],
\]
where $\mu$ and $\sigma$ denote the mean and
standard deviation, respectively.

We fix the GP approximation obtained with
$N_m=512$ Gaussian collocation measures
whose parameters are sampled from
$[-1,1]\times[0,1]$ as described above. We
consider two sets of uniform test measures,
each containing 1024 measures.
For both sets, we sample the mean $\mu$ and the standard
deviation $\sigma$ independently and uniformly. For the first set,
\textcolor{black}{we sample $\mu$ from $[-1,1]$ and $\sigma$ from $[0,1]$,
as for the collocation measures.}
For the second set, we keep the range of $\mu$ fixed at $[-1,1]$
but shift the sampling interval for $\sigma$ from $[0,1]$ to $[1,2]$.
For each set, we compute the relative $L^2$ error
defined in~\eqref{eq:hjb-differences} using the same eight time points
as for the Gaussian test measures. Table~\ref{tab:lq-hjb-uniform-tests}
reports the errors for both sets and for the Gaussian test measures.

\begin{table}[!htb]
	\centering
	\caption{
Linear-quadratic HJB equation.
Relative $L^2$ errors of the GP approximation $V^\dagger$
on Gaussian test measures and two sets of uniform test measures.
All three tests use the same 512 Gaussian collocation measures.
}
	\label{tab:lq-hjb-uniform-tests}
	\begin{tabular}{lccr}
		\toprule
		Test distribution & Mean range & Standard deviation range & Relative error \\
		\midrule
		Gaussian & $[-1,1]$ & $[0,1]$ & $1.62\times10^{-6}$ \\
		Uniform  & $[-1,1]$ & $[0,1]$ & $1.78\times10^{-6}$ \\
		Uniform  & $[-1,1]$ & $[1,2]$ & $3.08\times10^{-1}$ \\
		\bottomrule
	\end{tabular}
\end{table}

Table~\ref{tab:lq-hjb-uniform-tests} shows that
the GP approximation achieves comparable accuracy
on Gaussian and uniform test measures when their
parameters are sampled from the same ranges.
This is because both $V^\dagger$ and the exact
solution~\eqref{eq:lq-hjb-exact} depend on the
measure only through its first two moments.
Thus, Gaussian and uniform measures with the same
mean and variance yield identical approximation
errors.
However, when \textcolor{black}{we consider uniform test measures
with standard deviations in $[1,2]$ rather than those with standard
deviations in $[0,1]$}, the relative error
increases to $30.8\%$, indicating a loss of
accuracy outside the parameter range used
for collocation.

\textcolor{black}{This example shows that the GP approximation
can be accurate even when the test measures and the collocation measures
belong to different families of distributions. However, the accuracy
can deteriorate when the feature vectors of the test measures lie outside
the region covered by those of the collocation measures. This highlights
the importance of choosing collocation measures whose feature vectors
adequately cover the region of interest in the feature space.}

% END MANUSCRIPT BLOCK: sections/example_hjb.tex

\subsection{An MFG master equation with common noise}
\label{sec:example-common}

We next consider an MFG master equation with common noise
to examine the performance of the GP method in the presence
of second-order measure derivatives and mixed state-measure
derivatives. To facilitate the computation of reference
solutions, we consider a translation-invariant MFG on the torus $\T=\R/\mathbb Z$. The translation invariance allows
us to compute reference values by solving a deterministic
HJB-FP system, while the GP method is applied directly to
the master equation with common noise.
With $H(p)=|p|^2/2$, we consider the following master equation
\begin{equation}
	\begin{aligned}
		&\partial_tU=-(\nu+\beta)\,\partial_{xx}U+\tfrac12|\partial_xU|^2
		+\int_\T\Dm U(t,x,m,y)\,\partial_xU(t,y,m)\,m(\dd y)\\
		&\quad-(\nu+\beta)\int_\T\partial_y\Dm U(t,x,m,y)\,m(\dd y)
		-2\beta\int_\T\partial_x\Dm U(t,x,m,y)\,m(\dd y)\\
		&\quad-\beta\iint_{\T^2}D^2_{mm}U(t,x,m,y,y')\,m(\dd y)\,m(\dd y')
		-F(x,m),\quad \forall (t,x,m)\in[0,T)\times\T\times\Ptwo(\T),\\[2pt]
		&U(T,x,m)=G(x,m),\qquad \forall (x,m)\in\T\times\Ptwo(\T),
	\end{aligned}
	\label{eq:example-common-pde}
\end{equation}
with $T=1$, $\nu=\beta=0.05$, and the running cost
\begin{equation}
	\begin{aligned}
	 F(x,m)&=a\int_\T[1-\cos(2\pi(x-y))]\,m(\dd y)\\
	 &\quad+\lambda\int_\T J(x-y)\,
	 \log\!\left(\int_\T J(y-y')\,m(\dd y')\right)\dd y,
	 \qquad J(r)=e^{\cos(2\pi r)-1}.
	\end{aligned}
	\label{eq:example-common-cost}
\end{equation}
The two terms in $F$ describe competing interactions: the first
favors proximity to other agents, while the second penalizes
congestion. We also penalize congestion at the terminal time by taking
\begin{equation}
 G(x,m)=\int_\T J(x-y)\,m(\dd y).
 \label{eq:example-common-terminal}
\end{equation}
With $a=0.1$ and $\lambda=2$, both costs satisfy the
Lasry--Lions monotonicity condition~\cite{LasryLionsFiniteHorizon,LasryLions}.

To construct a GP prior on $\T\times\Ptwo(\T)$, we need to
characterize the similarity between state-measure pairs.
As in Subsection~\ref{sec:example-hjb}, we use the structure
of the costs to guide the choice of feature functions.
Note that the running and terminal costs depend on the
measure through convolutions with smooth periodic functions.
Since the Fourier coefficients of these functions decay
rapidly, we characterize the similarity between probability
measures through their low-frequency Fourier coefficients.
Here, we use four pairs of sine and
cosine functions, giving the encoding map 
\[
 w_8(m)=\left(
 \int_\T\cos(2\pi k y)\,m(\dd y),\
 \int_\T\sin(2\pi k y)\,m(\dd y)
 \right)_{k=1}^4.
\]

With this choice of feature functions, we place a zero-mean
GP prior on $U(t,\cdot,\cdot)$ at each fixed time $t$,
with covariance kernel
$K((x,m),(x',m'))=\kappa((x,w_8(m)),(x',w_8(m')))$.
To account for the periodicity of the state variable and
the proximity of the measure feature vectors, we construct
$\kappa$ as the product of a periodic kernel in the state
variable and a squared-exponential kernel in the feature
coordinates:
\begin{equation}
 \kappa((x,z),(x',z'))=
 \exp\!\left[
 \frac{\cos(2\pi(x-x'))-1}{\ell_x^2}
 -\frac{\|z-z'\|_2^2}{2\ell_m^2}
 \right],
 \label{eq:periodic-mfg-kernel}
\end{equation}
where $\ell_x=\ell_m=1$.
For numerical stability, we set the regularization parameter
$\epsilon$ to $10^{-8}$.

We construct the collocation set as a Cartesian product of
a set of spatial points and a set of probability measures. To construct collocation measures with different density
profiles on the torus, we consider probability measures
with densities of the form
\[
 \rho_m(y)
 =\omega\,q_{\tau_1}(y-c_1)
 +(1-\omega)\,q_{\tau_2}(y-c_2),
 \qquad
 q_\tau(r)
 =\frac{e^{\tau\cos(2\pi r)}}
 {\int_\T e^{\tau\cos(2\pi s)}\,\dd s}.
\]
Here $c_1$ and $c_2$ determine the locations of the two
components, $\tau_1$ and $\tau_2$ control their concentrations,
and $\omega$ determines their relative weights.
We generate $N_m=2048$ collocation measures by sampling
$c_1,c_2$ from $[0,1)$, $\tau_1,\tau_2$ from $[1,3]$,
and $\omega$ from $[0.2,0.8]$, independently and uniformly.
We also select 25 equally spaced spatial points
$x_j=j/25$, $j=0,\ldots,24$, on $\T$.
Taking their Cartesian product with the
$N_m$ collocation measures gives
$N=25N_m$ collocation points.
We exploit the Kronecker product structure described in
Subsection~\ref{subsec:kronecker} to compute the GP posterior coefficients.

Applying the method of Subsection~\ref{sec:mfg-solver}
to~\eqref{eq:example-common-pde} gives an ODE system of the
form~\eqref{eq:mfg-sample-ode} with $N$ unknowns. We evaluate the integrals in the feature encoding
and the master equation using the periodic
trapezoidal rule with 128 quadrature points. 
We solve this system backward
with SciPy's \texttt{solve\_ivp}~\cite{SciPy}, using the DOP853 method
with relative and absolute tolerances $10^{-8}$ and $10^{-10}$,
respectively.

To assess the generalization of the GP approximation
$U^\dagger$ to new population distributions, we generate
1024 test measures $\{m_i^{\mathrm{test}}\}_{i=1}^{1024}$
independently of the collocation measures, using the same
sampling rule and parameter ranges.
For each test measure $m_i^{\mathrm{test}}$, we compare
$U^\dagger(t,x,m_i^{\mathrm{test}})$ with a numerical
reference solution $U^*(t,x,m_i^{\mathrm{test}})$ on
the space-time grid
$(t_k,x_j)=(kT/39,j/64)$, $k=0,\ldots,39$, $j=0,\ldots,63$.

We compute the reference solution $U^*$
using the translation invariance of the
running and terminal costs. Specifically, for any $h\in\T$, we have $F(x+h,(\operatorname{id}+h)_\#m)=F(x,m)$ and  
 $G(x+h,(\operatorname{id}+h)_\#m)=G(x,m)$, 
where $(\operatorname{id}+h)_\#m$ denotes the pushforward
of $m$ under the translation $y\mapsto y+h$.
This invariance allows us to reduce the stochastic MFG
system to a deterministic one~\cite{LackerWebster}
(see Appendix~\ref{app:translation-invariance}). Consequently, to obtain the reference value of $U(t_k,x,m)$
for a given comparison time $t_k<T$ and test measure $m$,
it suffices to solve the following deterministic HJB-FP
system on $[t_k,T]$ with initial distribution $m$:

\begin{equation}
 \begin{alignedat}{2}
 &\partial_s\widetilde u=-\nu\partial_{xx}\widetilde u
       +\tfrac12|\partial_x\widetilde u|^2
       -F(x,\widetilde m_s), &&\qquad \forall (s,x)\in(t_k,T)\times\T,\\
 &\partial_s\widetilde\rho=\nu\partial_{xx}\widetilde\rho
       +\partial_x(\widetilde\rho\,\partial_x\widetilde u),
       &&\qquad \forall (s,x)\in(t_k,T)\times\T,\\[2pt]
 &\widetilde\rho(t_k,x)=\rho_m(x), \quad \widetilde u(T,x)=G(x,\widetilde m_T), &&\qquad \forall x\in\T,
 \end{alignedat}
 \label{eq:common-reference-system}
\end{equation}
with periodic boundary conditions and
$\widetilde m_s(\dd y)=\widetilde\rho(s,y)\,\dd y$.
At $t_k$, $\widetilde m_{t_k}=m$ and 
$\widetilde u(t_k,x)=U(t_k,x,m)$. We discretize
\eqref{eq:common-reference-system} using second-order finite
differences in space and the Crank--Nicolson method in time~\cite{LiFanYing},
with 1024 equally spaced spatial points and time step $T/1053$.
We solve the coupled discretized HJB-FP system for
$\widetilde u$ and $\widetilde\rho$ using Newton
iteration~\cite{AchdouPerez}, with preconditioned GMRES~\cite{SaadSchultz}
for each linear system. We use the computed value of
$\widetilde u(t_k,x)$ as the reference $U^*(t_k,x,m)$.
At $t_k=T$, we use the terminal cost $G(x,m)$ directly.

\begin{figure}[!htbp]
	\centering
	\captionsetup[subfigure]{skip=1pt}
	\subpanel{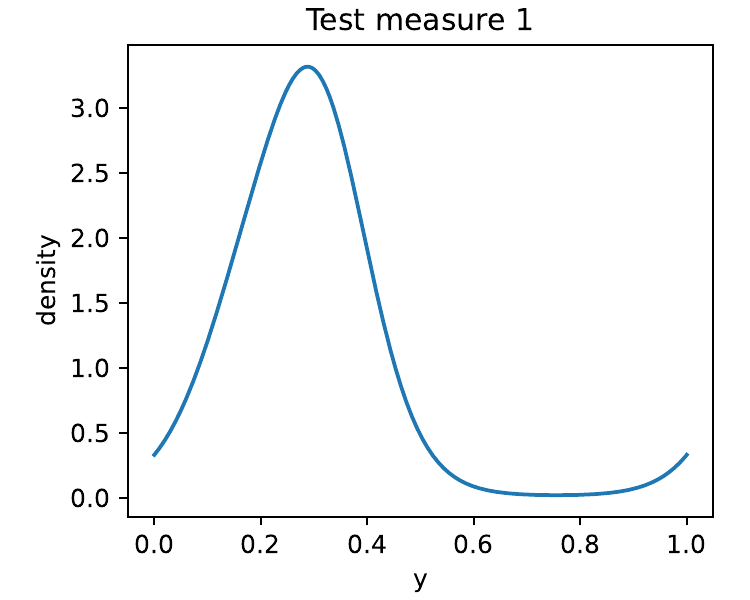}{Density of $m_1^{\color{black}\mathrm{test}}$.}\hfill
	\subpanel{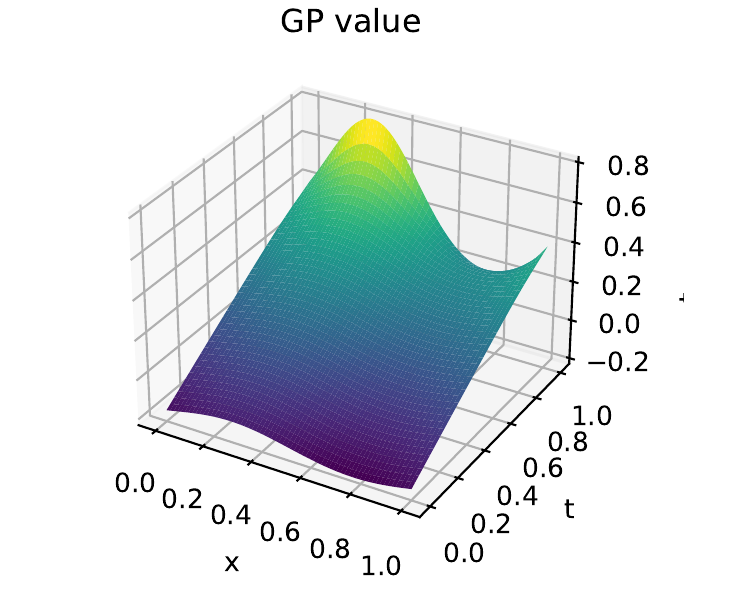}{GP value.}\hfill
	\subpanel{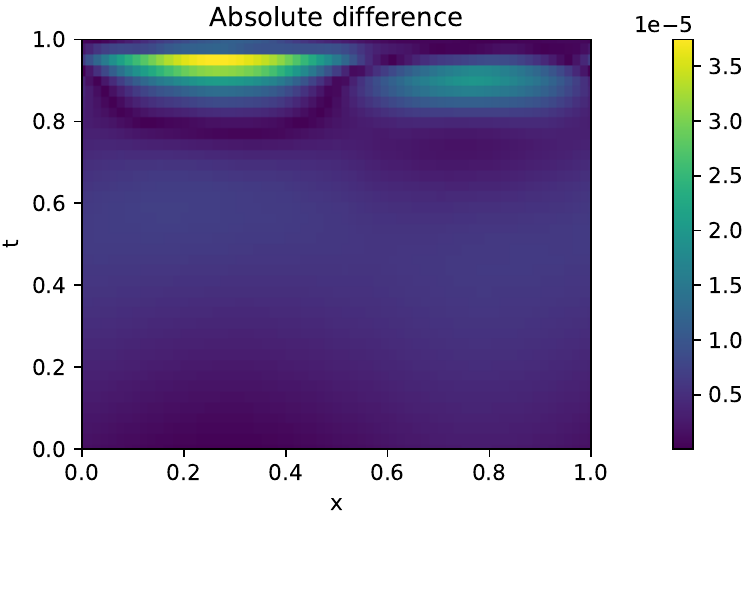}{Absolute difference.}
	\par
	\subpanel{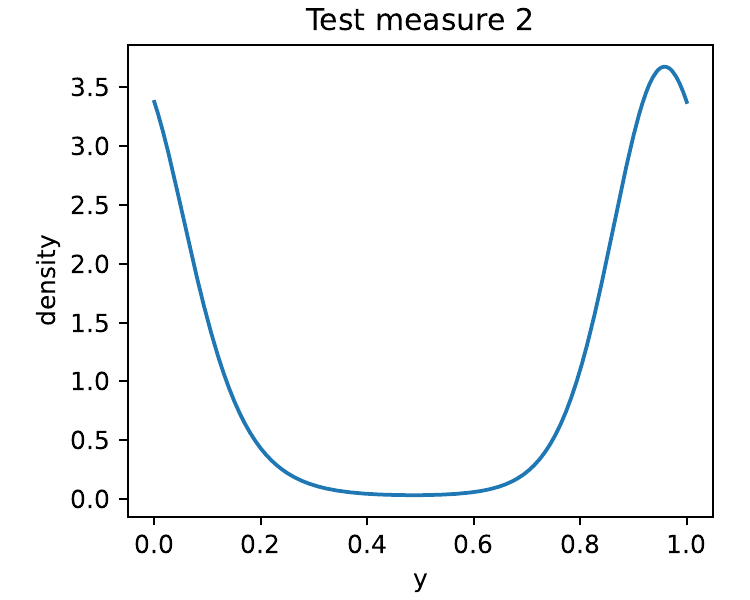}{Density of $m_2^{\color{black}\mathrm{test}}$.}\hfill
	\subpanel{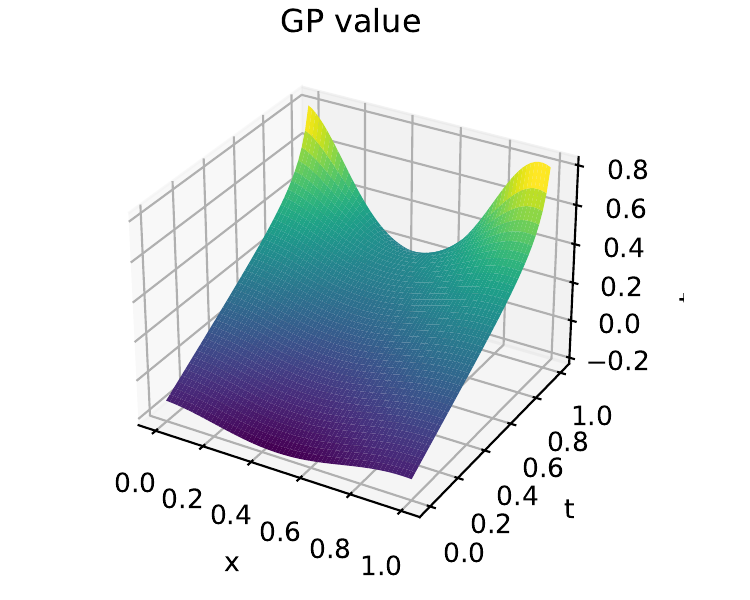}{GP value.}\hfill
	\subpanel{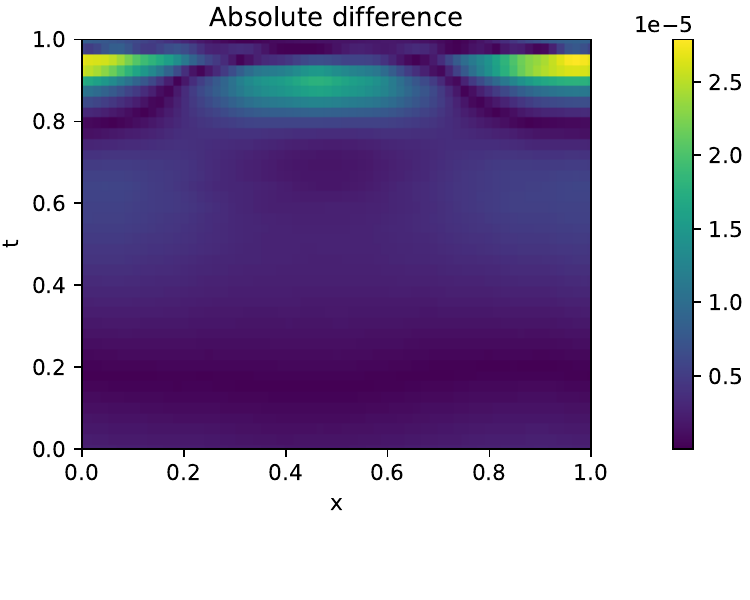}{Absolute difference.}
	\par
	\subpanel{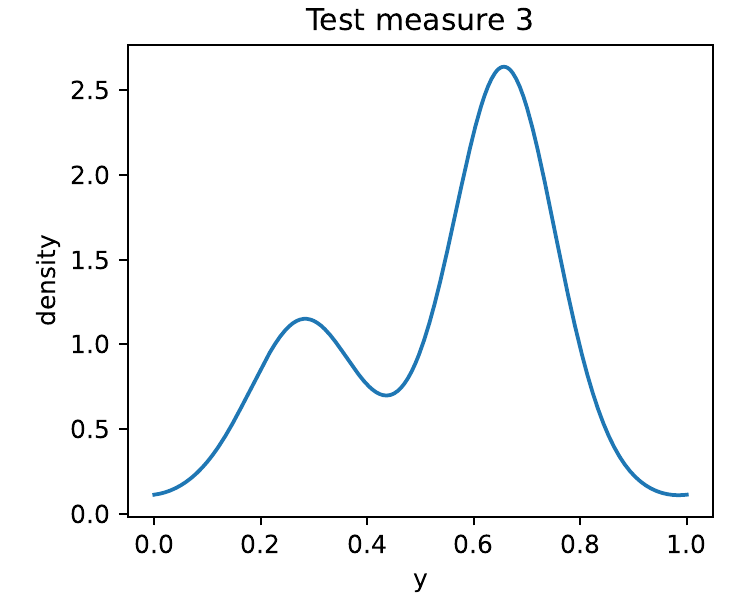}{Density of $m_3^{\color{black}\mathrm{test}}$.}\hfill
	\subpanel{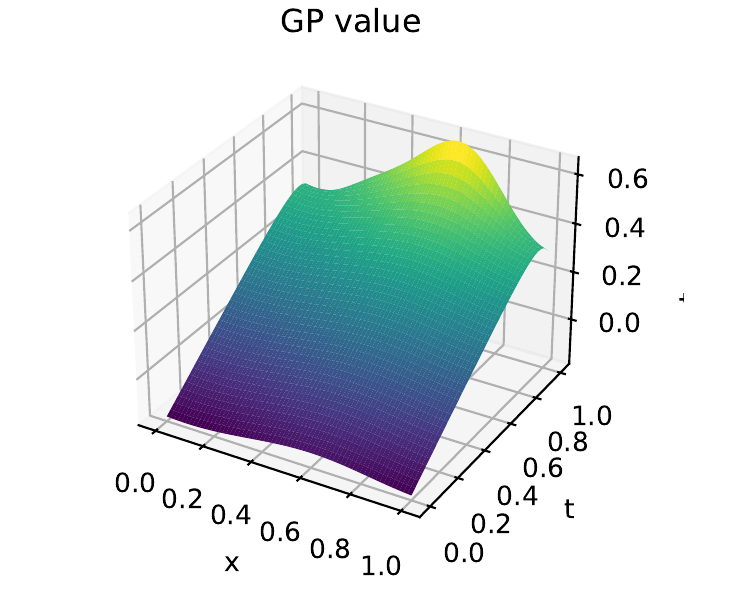}{GP value.}\hfill
	\subpanel{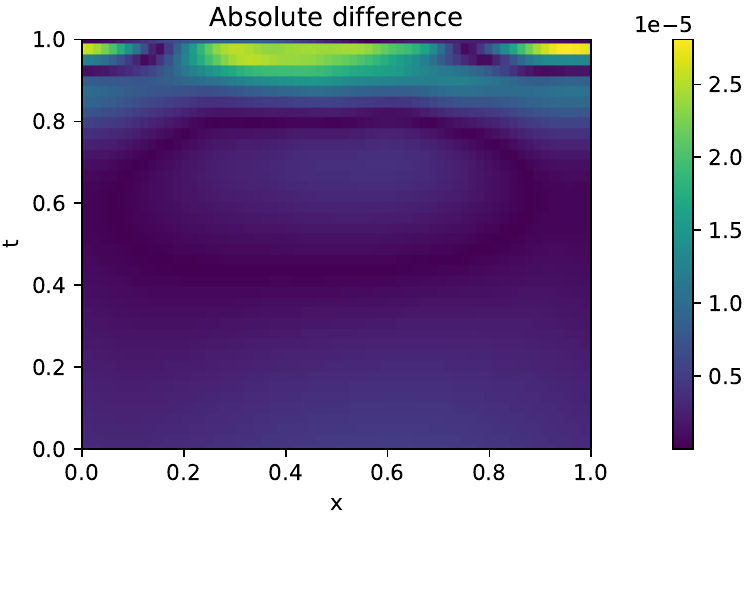}{Absolute difference.}
	\caption{MFG with common noise. Each row shows a test density, the GP
		value $U^\dagger(t,x,m_i^{\color{black}\mathrm{test}})$, and $|U^\dagger-U^*|$, from left to right.}
	\label{fig:selected-common}
\end{figure}

Similar to~\eqref{eq:hjb-differences}, we quantify the
difference between the GP approximation and the numerical
reference solution over all test measures, comparison
times, and spatial points by
\begin{equation}
 \begin{aligned}
 E_{\mathrm{rel}}&=
 \left(
 \frac{\sum_{i,k,j}|U^\dagger(t_k,x_j,m_i^{\mathrm{test}})
 -U^*(t_k,x_j,m_i^{\mathrm{test}})|^2}
 {\sum_{i,k,j}|U^*(t_k,x_j,m_i^{\mathrm{test}})|^2}
 \right)^{1/2},\\
 E_{\max}&=
 \max_{i,k,j}|U^\dagger(t_k,x_j,m_i^{\mathrm{test}})
 -U^*(t_k,x_j,m_i^{\mathrm{test}})|.
 \end{aligned}
 \label{eq:mfg-differences}
\end{equation}
We obtain $E_{\mathrm{rel}}=2.41\times10^{-5}$ and
$E_{\max}=7.86\times10^{-5}$.
Figure~\ref{fig:selected-common} shows the GP value and its pointwise
absolute error for the first three test measures on the same space-time grid.

Computing the numerical reference value
$U^*(t,x,m)$ requires solving a coupled
HJB-FP system for each initial time
and \textcolor{black}{each} population measure.
In contrast, the proposed GP method constructs
an approximation $U^\dagger$ on
$[0,T]\times\Om\times\Ptwo(\Om)$.
Once the collocation ODE system has been solved,
$U^\dagger$ can be evaluated at new states and
measures without further HJB-FP solves.

\FloatBarrier
\subsection{A displacement-monotone MFG on a two-dimensional state space}
\label{sec:example-displacement}
We next consider an MFG on a two-dimensional
state space without common noise.
Both the running and terminal costs satisfy
the displacement monotonicity condition~\cite{GangboMeszarosMouZhang,BansilMeszarosMou,MeszarosMou2024}, while the running
cost does not satisfy the Lasry--Lions
monotonicity condition (see Appendix~\ref{app:displacement-monotonicity}). Specifically, we consider
the master equation
\begin{equation}
 \begin{aligned}
 &\partial_tU=-\nu\Delta_xU+\tfrac12|\nabla_xU|^2
 +\int_{\R^2}\Dm U(t,x,m,y)\cdot\nabla_xU(t,y,m)\,m(\dd y)\\
 &\quad-\nu\int_{\R^2}\divg_y\Dm U(t,x,m,y)\,m(\dd y)
 -F(x,m),\quad \forall (t,x,m)\in[0,T)\times\R^2\times\Ptwo(\R^2),\\[2pt]
 &U(T,x,m)=G(x,m),\qquad \forall (x,m)\in\R^2\times\Ptwo(\R^2),
 \end{aligned}
 \label{eq:example-coordination-pde}
\end{equation}
where $T=0.5$, $\nu=0.05$, and the running and terminal costs are
\begin{equation}
 \begin{aligned}
 F(x,m)&=0.002\int_{\R^2}\bigl(\sqrt{0.04+|x-y|^2}-0.2\bigr)\,m(\dd y),\\
 G(x,m)&=0.03\int_{\R^2}\Bigl[(1+x_2)^2(1+y_2)^2+4\log\cosh(2x_1)\log\cosh(2y_1)+4x_2^2y_2^2\Bigr]m(\dd y).
 \end{aligned}
 \label{eq:example-displacement-cost}
\end{equation}
The running cost penalizes the distance from other agents.
Although we do not know a priori how the solution $U(t,x,m)$
depends on the measure $m$, we can use our knowledge of the
cost functions to guide the construction of the GP covariance
kernel. As in the previous example, we use trigonometric functions
as feature functions. Specifically, we take
\[
 \psi_{2k-1}(y)=\cos\Bigl(\frac{p_k y_1+q_k y_2}{2}\Bigr),\qquad
 \psi_{2k}(y)=\sin\Bigl(\frac{p_k y_1+q_k y_2}{2}\Bigr),\qquad
 k=1,\ldots,24,
\]
where
\[
 \{(p_k,q_k)\}_{k=1}^{24}
 =\bigl(\{0\}\times\{1,2,3\}\bigr)
 \cup\bigl(\{1,2,3\}\times\{-3,\ldots,3\}\bigr).
\]
The terminal cost depends on $m$ only through the integrals
$\int(1+y_2)^2\,m(\dd y)$, $\int\log\cosh(2y_1)\,m(\dd y)$, and
$\int y_2^2\,m(\dd y)$. Thus, we incorporate this prior knowledge into the GP covariance
kernel by including the additional feature functions
\[
 \psi_{49}(y)=\frac{(1+y_2)^2}{2},\qquad
 \psi_{50}(y)=\frac{\log\cosh(2y_1)}{2},\qquad
 \psi_{51}(y)=\frac{y_2^2}{2}.
\]
With the above 51 feature functions, we define the encoding
map following~\eqref{eq:encoder} by
\[
 w_{51}(m)=\left(
 \int_{\R^2}\psi_\ell(y)\,m(\dd y)
 \right)_{\ell=1}^{51}.
\]
We characterize the similarity between probability measures
through the proximity of their feature vectors. Accordingly,
at each fixed time $t$, we place a zero-mean GP prior on
$U(t,\cdot,\cdot)$ with covariance kernel on
$\R^2\times\Ptwo(\R^2)$ given by
\[
 K((x,m),(x',m'))
 =\kappa((x,w_{51}(m)),(x',w_{51}(m'))),
\]
where $\kappa$ is the product of squared-exponential covariance
kernels in the state variable and the feature coordinates,
\[
 \kappa((x,z),(x',z'))=
 \exp\!\left(-\frac{|x-x'|^2}{2\ell_x^2}
             -\frac{\|z-z'\|_2^2}{2\ell_m^2}\right).
\]
We take $\ell_x=0.6$ and $\ell_m=8$. For numerical stability,
we set the regularization parameter $\epsilon$ to $10^{-8}$.

Next, we construct
the collocation set as a Cartesian product of a set of
spatial points and a set of probability measures.
To construct collocation measures, we consider probability
measures with densities of the form
\begin{equation}
 \rho_m(y)=\frac{1}{N_c}\sum_{j=1}^{N_c} q_\sigma(y-c_j),
 \qquad
 q_\sigma(y)=\frac{1}{2\pi\sigma^2}
 \exp\!\left(-\frac{|y|^2}{2\sigma^2}\right).
 \label{eq:displacement-mixture-density}
\end{equation}
Here $N_c$ is the number of Gaussian components, $c_j$ is the
center of component $j$, and $\sigma$ is their common standard deviation.
We generate $N_m=16384$ collocation measures by sampling
$N_c$ uniformly from $\{1,\ldots,8\}$ and $\sigma$ uniformly
from $[0.1,0.3]$, independently, with the centers $c_j$
sampled independently and uniformly from $[-1.25,1.25]^2$.
For the state variable, we choose $41\times41$ equally
spaced points in $[-4,4]^2$. Taking the Cartesian product
of these spatial points and the $N_m$ sampled measures
gives a total of $N=41\times 41 \times N_m=27\,541\,504$ collocation
points in $\R^2\times\Ptwo(\R^2)$.
Since both the covariance kernel and the collocation set have
a product structure, we use the method described in
Subsection~\ref{subsec:kronecker} to compute the GP posterior coefficients
without assembling the full $N\times N$ covariance matrix.

Applying the method of Subsection~\ref{sec:mfg-solver}
to~\eqref{eq:example-coordination-pde} gives an ODE system
of the form~\eqref{eq:mfg-sample-ode} with $N$ unknowns. 
Since the collocation measures are Gaussian mixtures,
the integrals of the trigonometric feature functions
and their Laplacians against these measures can be
evaluated analytically. To numerically evaluate the
remaining  integrals involved in the encoding
map~\eqref{eq:encoder} and the ODE
system~\eqref{eq:mfg-sample-ode}, we use a $16\times16$
Gauss--Hermite quadrature rule for each Gaussian component. Starting from the terminal values, we solve the ODE system backward with SciPy's
\texttt{solve\_ivp}~\cite{SciPy}, using the DOP853 method
with relative and absolute tolerances $10^{-8}$ and
$10^{-10}$, respectively.

We denote the GP approximation of the master
equation solution by $U^\dagger$.
To assess its accuracy, we generate 200 test measures
independently of the collocation measures. Each test measure
has a density of the form~\eqref{eq:displacement-mixture-density}.
We sample $N_c$ uniformly from $\{1,\ldots,8\}$, draw the
centers $c_j$ independently and uniformly from $[-1,1]^2$,
and fix $\sigma=0.15$.
These parameters lie within the ranges used to generate
the collocation measures.
For each test measure $m_i$, we compare
$U^\dagger(t,x,m_i)$ with the numerical reference
value $U^*(t,x,m_i)$ at
$t_k=kT/19$, $k=0,\ldots,19$, and at the $256\times256$ cell centers of the mesh
that lie in $[-2,2]^2$.

\begin{samepage}
For each initial time $t_k<T$ and test measure $m_i$, we compute
the reference values by solving the HJB-FP system
\begin{equation}
 \begin{alignedat}{2}
 &\partial_s u_s=-\nu\Delta_x u_s+\tfrac12|\nabla_x u_s|^2-F(x,m_s),
 &&\qquad \forall (s,x)\in(t_k,T)\times\R^2,\\
 &\partial_s\rho_s=\nu\Delta_x\rho_s+\divg_x(\rho_s\nabla_x u_s),
 &&\qquad \forall (s,x)\in(t_k,T)\times\R^2,\\[2pt]
 &\rho_{t_k}(x)=\rho_{m_i}(x),\quad u_T(x)=G(x,m_T),
 &&\qquad \forall x\in\R^2,
 \end{alignedat}
 \label{eq:displacement-reference-system}
\end{equation}
where $m_s(\dd y)=\rho_s(y)\,\dd y$ and $F$ and $G$ are given
by~\eqref{eq:example-displacement-cost}.
\textcolor{black}{Since} $U(t_k,x,m_i)=u_{t_k}(x)$, \textcolor{black}{we use} the numerical
approximation of $u_{t_k}(x)$ as the reference value $U^*(t_k,x,m_i)$.
At $t_k=T$, we use the terminal cost $G(x,m_i)$ directly.
\end{samepage}

The HJB-FP system~\eqref{eq:displacement-reference-system} is \textcolor{black}{defined} on
$\R^2$. For the numerical computation, we restrict the spatial domain
to $[-4,4]^2$ and impose homogeneous Neumann boundary conditions.
Following~\cite{LiFanYing}, we discretize
the system using second-order finite
differences on a $512\times512$ cell-centered mesh
and the Crank--Nicolson method with time step
$T/76$.
The resulting nonlinear system is solved
by Newton iteration~\cite{AchdouPerez} with preconditioned GMRES.

We use~\eqref{eq:mfg-differences} to compute the relative $L^2$
error and the maximum absolute error over the 200 test measures
and the $20\times256\times256$ space-time grid.
We obtain $E_{\mathrm{rel}}=2.89\times10^{-5}$
and $E_{\max}=6.33\times10^{-5}$.

\begin{figure}[!htbp]
 \centering
 \subpanel{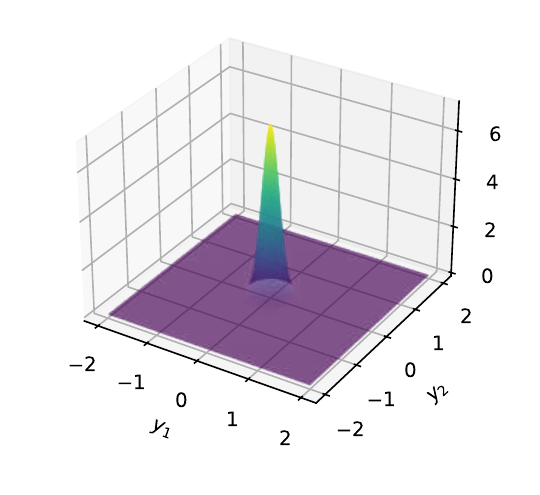}{Central peak.}\hfill
 \subpanel{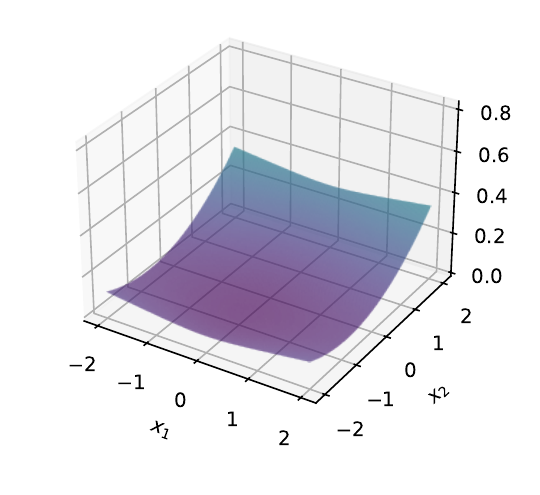}{GP value.}\hfill
 \subpanel{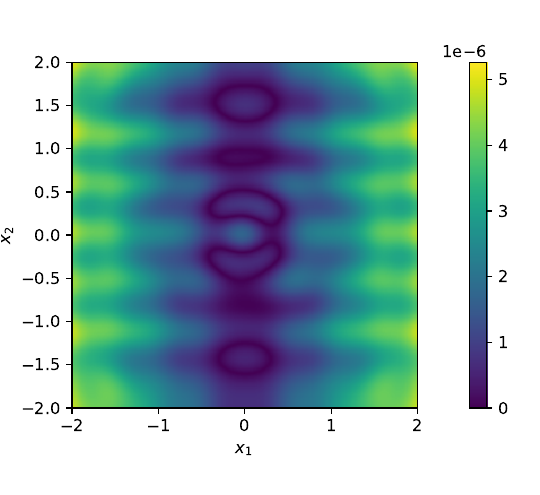}{Absolute difference.}
 \par\medskip
 \subpanel{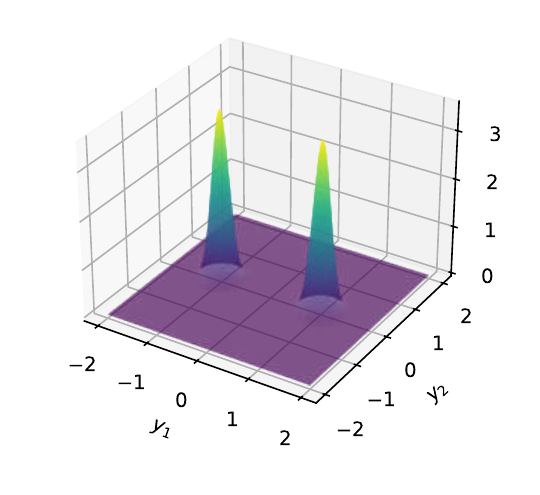}{Two peaks.}\hfill
 \subpanel{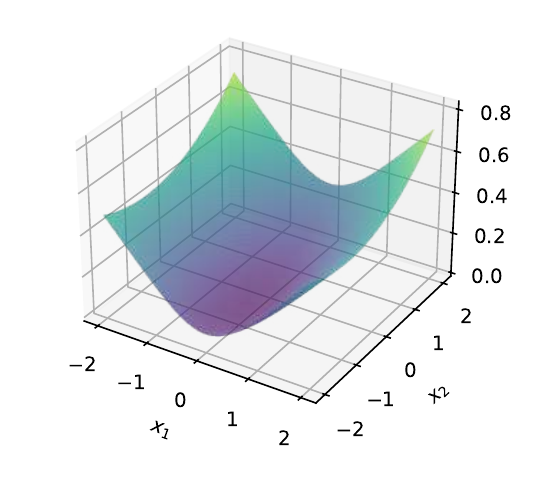}{GP value.}\hfill
 \subpanel{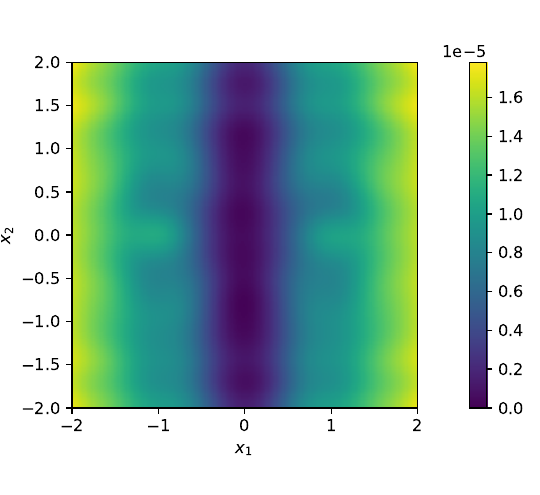}{Absolute difference.}
 \par\medskip
 \subpanel{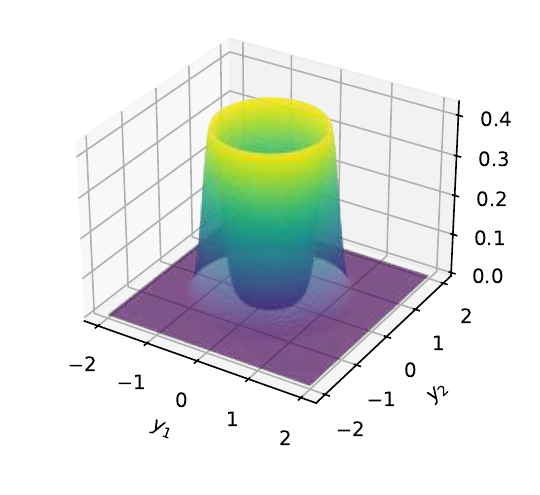}{Ring.}\hfill
 \subpanel{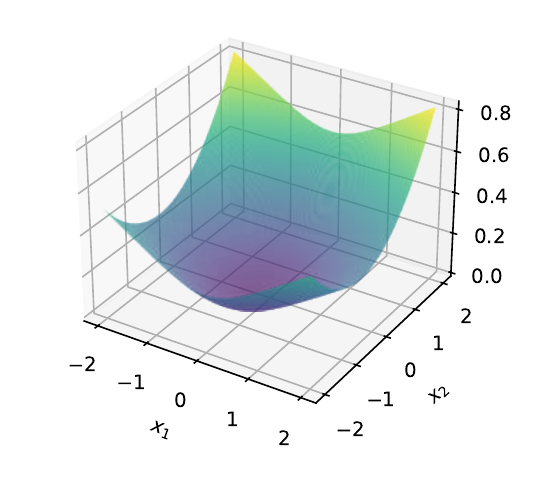}{GP value.}\hfill
 \subpanel{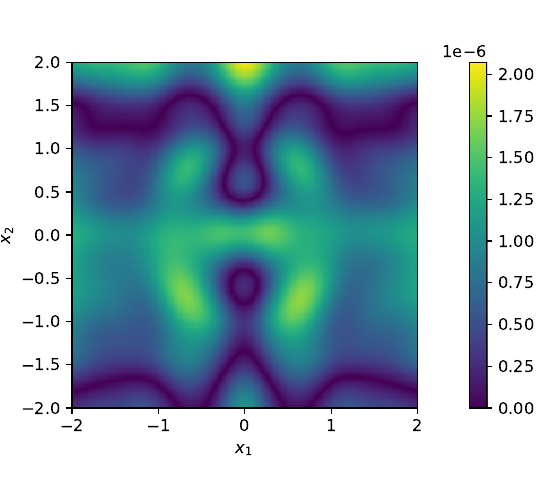}{Absolute difference.}
 \caption{Two-dimensional displacement-monotone MFG. For each
prescribed measure $m_i$, $i=1,2,3$, we plot its density
$\rho_i$, the GP approximation $U^\dagger(0,x,m_i)$,
and the pointwise absolute difference
$|U^\dagger(0,x,m_i)-U^*(0,x,m_i)|$ from left to right, where $U^*$ denotes the reference.}
 \label{fig:selected-displacement}
\end{figure}

We next examine the pointwise differences
between $U^\dagger$ and the reference solution $U^*$
for individual measures. Specifically, we consider three
probability measures whose densities have a single peak,
two separated peaks, and a ring-shaped profile, respectively.
Their densities are given by
\[
 \rho_1(y)=q_\sigma(y),\quad
 \rho_2(y)=\tfrac12\bigl[q_\sigma(y-(1,0))+q_\sigma(y+(1,0))\bigr],\quad
 \rho_3(y)=\frac{1}{2\pi}\int_0^{2\pi}
 q_\sigma\bigl(y-(\cos\varphi,\sin\varphi)\bigr)\,\dd\varphi,
\]
with $\sigma=0.15$. The ring-shaped measure is a continuous mixture of Gaussian
measures with centers distributed uniformly on the \textcolor{black}{unit circle}, whereas the collocation measures are mixtures of
at most eight Gaussian components. Thus, the ring-shaped measure  lies outside
the family of collocation measures. Let $m_i$ denote the probability measure with density
$\rho_i$, $i=1,2,3$. For each fixed $m_i$, we compare
$U^\dagger(0,x,m_i)$ with $U^*(0,x,m_i)$.
Figure~\ref{fig:selected-displacement} shows the density
$\rho_i$, the GP approximation $U^\dagger(0,x,m_i)$,
and the pointwise absolute difference
$|U^\dagger(0,x,m_i)-U^*(0,x,m_i)|$ for $i=1,2,3$.  Unlike in the linear-quadratic example in
Subsection~\ref{sec:example-hjb}, we do not know explicitly
how the solution depends on the measure.
Nevertheless, the results for the ring-shaped measure
suggest that the proposed method can generalize beyond
the family of collocation probability measures.

% \begin{table}[!htb]
%  \centering
%  \caption{Differences for the three prescribed measures in
%  Figure~\ref{fig:selected-displacement}. For each measure,
%  $E_{\mathrm{rel}}$ and $E_{\max}$ use the four comparison times
%  and the $33\times33$ spatial grid.}
%  \label{tab:displacement-prescribed}
%  \begin{tabular}{lrr}
%  \toprule
%  Measure & $E_{\mathrm{rel}}$ (\%) & $E_{\max}$ \\
%  \midrule
%  Central peak & $0.00250$ & $7.86\times10^{-6}$ \\
%  Two peaks & $0.00168$ & $1.73\times10^{-5}$ \\
%  Ring & $0.000172$ & $2.05\times10^{-6}$ \\
%  \bottomrule
%  \end{tabular}
% \end{table}

\FloatBarrier
% END MANUSCRIPT BLOCK: sections/numerics.tex
% BEGIN MANUSCRIPT BLOCK: sections/conclusion.tex
\section{Conclusions}
\label{sec:conclusion}
We have developed a GP method for solving PDEs on
spaces of probability measures, with applications
to HJB equations and MFG master equations. At each fixed time, we approximate the solution by the posterior mean of a GP.   
Substituting this approximation into the original PDE at the collocation points gives a system of
ODEs for the approximate solution values at these points.

The numerical experiments demonstrate the
applicability of the proposed method to HJB
and MFG master equations.
In the linear-quadratic HJB example, the GP
approximation achieves high accuracy on test
measures from different distribution families
when their first two moments are well represented
by the collocation measures.
However, the approximation error increases
substantially when the test measures extend
beyond the parameter range used for collocation.
For the MFG master equations, the GP approximations
agree closely with numerical reference values
on independent test measures.

These results highlight the importance
of selecting appropriate feature functions and
collocation measures.
In particular, improving the coverage of
the relevant feature space may improve
the accuracy of the GP approximation.
A natural direction for future work is to
develop adaptive strategies for selecting
collocation measures, potentially guided by
the GP posterior variance and the PDE residual.

\section*{Acknowledgments}
The author acknowledges research start-up funding from the
University Development Fund (UDF) of The Chinese University
of Hong Kong, Shenzhen (Grant No. UDF03004680).

\appendix

\section{Derivation of the MFG master equation}
\label{app:master-derivation}
For each initial time and population distribution, the HJB-FP
system~\eqref{eq:app-stochastic-mfg} gives the value $u_s(x)$ of
an agent at state $x$ and time $s$. We seek a single function $U$
that gives this value in terms of $s$, $x$, and the current
population distribution $m_s$. We follow~\cite{BensoussanFrehseYam}
in deriving the master equation~\eqref{eq:mfg}. We also refer the reader
to~\cite{CarmonaDelarueMaster}
and~\cite{CardaliaguetDelarueLasryLions2019}
for alternative derivations. We assume that the HJB-FP system has a
unique solution that depends continuously on the initial distribution.
We also assume sufficient regularity and integrability for the
calculations below.

\paragraph{The identity $u_s(x)=U(s,x,m_s)$.}
Fix $t_0\in[0,T)$ and $m\in\Ptwo(\Om)$, and let $(u_s,m_s,Z_s)$
solve~\eqref{eq:app-stochastic-mfg} on $[t_0,T]$ with $m_{t_0}=m$.
We define $U(t_0,x,m)=u_{t_0}(x)$, the equilibrium value of an agent
that starts from $x$ at time $t_0$. Given the common noise up to time
$s$, the remaining game on $[s,T]$ is an MFG with initial distribution
$m_s$. By the definition of $U$ and the uniqueness of the solution
to the HJB-FP system, we have
\begin{equation}
 u_s(x)=U(s,x,m_s),\qquad s\in[t_0,T],
 \label{eq:app-master-representation}
\end{equation}
with $U(T,x,m)=G(x,m)$. The function $U$ is deterministic, and the
randomness enters only through $m_s$.

\paragraph{Computing $\dd U(s,x,m_s)$ and $\dd u_s(x)$.}
Fix $x\in\Om$. Applying It\^o's formula to $U(s,x,m_s)$ and using
the FP equation in~\eqref{eq:app-stochastic-mfg}
and the identity~\eqref{eq:app-master-representation}, we obtain
\begin{equation}
 \begin{aligned}
 \dd U(s,x,m_s)
 ={}&\Bigl[\partial_s U(s,x,m_s)
 +(\nu+\beta)\int_\Om\divg_yD_mU(s,x,m_s,y)m_s(\dd y)\\
 &\quad-\int_\Om D_mU(s,x,m_s,y)\cdot D_pH(s,y,m_s,\nabla_x U(s,y,m_s))\,m_s(\dd y)\\
 &\quad+\beta\iint_{\Om^2}\Tr\!\left[D^2_{mm}U(s,x,m_s,y,y')\right]
                  m_s(\dd y)m_s(\dd y')\Bigr]\dd s\\
 &+\sqrt{2\beta}\left(\int_\Om D_mU(s,x,m_s,y)m_s(\dd y)\right)
       \cdot\dd B_s .
 \end{aligned}
 \label{eq:app-measure-ito}
\end{equation}
The stochastic HJB equation in~\eqref{eq:app-stochastic-mfg} gives
\begin{equation}
 \begin{aligned}
 \dd u_s(x)
 ={}&\bigl[H(s,x,m_s,\nabla_x u_s(x))-F(s,x,m_s)
        -(\nu+\beta)\Delta_xu_s(x)\\
 &\qquad-\sqrt{2\beta}\,\divg_x Z_s(x)\bigr]\dd s
        +Z_s(x)\cdot\dd B_s .
 \end{aligned}
 \label{eq:app-hjb-ito}
\end{equation}

\paragraph{The master equation for $U$.}
Since $u_s(x)=U(s,x,m_s)$, the coefficient of $\dd B_s$
in~\eqref{eq:app-hjb-ito} equals that in~\eqref{eq:app-measure-ito}. Thus
\begin{equation}
 Z_s(x)=\sqrt{2\beta}
 \int_\Om D_mU(s,x,m_s,y)m_s(\dd y).
 \label{eq:app-equilibrium-z}
\end{equation}
Taking the divergence with respect to $x$, we obtain
\[
 -\sqrt{2\beta}\,\divg_x Z_s(x)
 =-2\beta\int_\Om\divg_xD_mU(s,x,m_s,y)m_s(\dd y).
\]
Equating the coefficients of $\dd s$ in~\eqref{eq:app-measure-ito}
and~\eqref{eq:app-hjb-ito} and solving for $\partial_s U$ gives
\begin{equation}
 \begin{aligned}
 \partial_s U(s,x,m_s)
 ={}&H(s,x,m_s,\nabla_x U(s,x,m_s))-F(s,x,m_s)-(\nu+\beta)\Delta_x U(s,x,m_s)\\
 &+\int_\Om D_mU(s,x,m_s,y)\cdot D_pH(s,y,m_s,\nabla_x U(s,y,m_s))\,m_s(\dd y)\\
 &-(\nu+\beta)\int_\Om\divg_yD_mU(s,x,m_s,y)m_s(\dd y)\\
 &-2\beta\int_\Om\divg_xD_mU(s,x,m_s,y)m_s(\dd y)\\
 &-\beta\iint_{\Om^2}\Tr\!\left[D^2_{mm}U(s,x,m_s,y,y')\right]m_s(\dd y)m_s(\dd y').
 \end{aligned}
 \label{eq:app-master-drift}
\end{equation}
When $\beta=0$, the last two integrals vanish and $Z_s=0$.
As $s$ approaches $t_0$ from above,
$m_s$ converges to its initial distribution $m$. Taking this limit
on both sides of~\eqref{eq:app-master-drift} gives the master
equation~\eqref{eq:mfg} at $(t_0,x,m)$.
Since $t_0$ and $m$ are arbitrary, $U$
satisfies~\eqref{eq:mfg} on $[0,T)\times\Om\times\Ptwo(\Om)$, with
$U(T,x,m)=G(x,m)$.

\paragraph{Reference values.}
For each initial pair $(t_0,m)$, we solve the HJB-FP system
numerically. In view of~\eqref{eq:app-master-representation}, we use
the computed value of $u_{t_0}(x)$ as the reference value
$U^*(t_0,x,m)$ in Section~\ref{sec:numerics}. Without common
noise, as in Subsection~\ref{sec:example-displacement}, this system
reads
\begin{equation}
 \begin{aligned}
  \partial_su_s
  &=-\nu\Delta_xu_s
    +H(s,x,m_s,\nabla_xu_s)-F(s,x,m_s),
    &&\forall(s,x)\in(t_0,T)\times\Om,\\
  \partial_sm_s
  &=\nu\Delta_xm_s
    +\operatorname{div}_x\left(
       m_sD_pH(s,x,m_s,\nabla_xu_s)
     \right),
    &&\forall(s,x)\in(t_0,T)\times\Om,\\
  m_{t_0}&=m,\qquad u_T(x)=G(x,m_T),
    &&\forall x\in\Om.
 \end{aligned}
 \label{eq:intro-mfg-system}
\end{equation}

\section{Derivatives of the GP representation}
\label{app:kernel-measure-derivatives}
This section derives the measure derivatives of the GP approximation
$\widehat U(t,x,m)=\gamma_t(x,w_M(m))$ used
in~\eqref{eq:mfg-measure-derivative}. Since $\widehat U$ depends on $m$
only through the linear encoding $w_M$, all these derivatives follow
from the ordinary chain rule.

\paragraph{Measure derivatives.}
For fixed $(t,x)$, the linear functional derivative of $U$ with respect
to $m$ is characterized by
\[
 \left.\frac{\dd}{\dd\varepsilon}
 U(t,x,(1-\varepsilon)m+\varepsilon n)
 \right|_{\varepsilon=0^+}
 =\int_\Om\frac{\delta U}{\delta m}(t,x,m,y)\,(n-m)(\dd y),
 \qquad \forall m,n\in\Ptwo(\Om).
\]
Since $m$ and $n$ have the same total mass, $\delta U/\delta m$ is
determined only up to an additive constant.
For smooth $U$, the first and second Lions derivatives~\cite{CardaliaguetDelarueLasryLions2019,CarmonaDelarue} are given by
\[
 D_mU(t,x,m,y)=\nabla_y\frac{\delta U}{\delta m}(t,x,m,y),\qquad
 D^2_{mm}U(t,x,m,y,y')=\nabla_y\nabla_{y'}^\top
 \frac{\delta^2U}{\delta m^2}(t,x,m,y,y').
\]

\paragraph{Linear functional derivatives of $\widehat U$.}
Let $m_\varepsilon=(1-\varepsilon)m+\varepsilon n$ and $z=w_M(m)$. By
the linearity of~\eqref{eq:encoder},
$w_M(m_\varepsilon)=z+\varepsilon(w_M(n)-z)$, and the chain rule gives
\[
 \left.\frac{\dd}{\dd\varepsilon}
 \widehat U(t,x,m_\varepsilon)\right|_{\varepsilon=0^+}
 =\int_\Om\Bigl(\sum_{\ell=1}^M
 \partial_{z_\ell}\gamma_t(x,z)\psi_\ell(y)\Bigr)(n-m)(\dd y).
\]
We therefore take
\begin{equation}
 \frac{\delta\widehat U}{\delta m}(t,x,m,y)
 =\sum_{\ell=1}^M\partial_{z_\ell}\gamma_t(x,z)\psi_\ell(y),\qquad
 \frac{\delta^2\widehat U}{\delta m^2}(t,x,m,y,y')
 =\sum_{\ell,r=1}^M\partial_{z_\ell z_r}\gamma_t(x,z)
 \psi_\ell(y)\psi_r(y').
 \label{eq:app-functional-derivatives}
\end{equation}

\paragraph{Lions derivatives and state derivatives.}
Differentiating~\eqref{eq:app-functional-derivatives} in $y$ and $y'$
gives
\[
 \begin{aligned}
 D_m\widehat U(t,x,m,y)
 &=\sum_{\ell=1}^M\partial_{z_\ell}\gamma_t(x,z)\nabla\psi_\ell(y),\qquad
 D_yD_m\widehat U(t,x,m,y)
 =\sum_{\ell=1}^M\partial_{z_\ell}\gamma_t(x,z)D^2\psi_\ell(y),\\
 D^2_{mm}\widehat U(t,x,m,y,y')
 &=\sum_{\ell,r=1}^M\partial_{z_\ell z_r}\gamma_t(x,z)
 \nabla\psi_\ell(y)\nabla\psi_r(y')^\top.
 \end{aligned}
\]
The encoding does not depend on $x$, so
$\nabla_x\widehat U=\nabla_x\gamma_t(x,z)$,
$\Delta_x\widehat U=\Delta_x\gamma_t(x,z)$, and
\[
 \divg_xD_m\widehat U(t,x,m,y)
 =\sum_{\ell=1}^M\nabla_x\partial_{z_\ell}\gamma_t(x,z)
 \cdot\nabla\psi_\ell(y).
\]
Together with the traces of $D_yD_m\widehat U$ and
$D^2_{mm}\widehat U$, these identities
give~\eqref{eq:mfg-measure-derivative}. For the HJB equation, we obtain
the measure derivatives of $\widehat V(t,m)=\gamma_t(w_M(m))$ by
omitting $x$ in the formulas for $D_m\widehat U$, $D_yD_m\widehat U$,
and $D^2_{mm}\widehat U$.

\section{Removing common noise by translation}
\label{app:translation-invariance}

Following~\cite{LackerWebster}, we show that the stochastic MFG system in
Subsection~\ref{sec:example-common} can be reduced to
a deterministic HJB-FP system.

\paragraph{Translation invariance of the costs.}

For any $h\in\T$, let $(\operatorname{id}+h)_\#m$
denote the pushforward of $m$ under the translation
$y\mapsto y+h$, with addition taken modulo one.

We first verify that the running and terminal costs
in~\eqref{eq:example-common-cost}
and~\eqref{eq:example-common-terminal} are invariant
under this translation. By the definition of the
pushforward measure and a change of variables in the
outer integral, we have
\[
\begin{aligned}
 &F(x+h,(\operatorname{id}+h)_\#m)
 =a\int_\T[1-\cos(2\pi(x+h-(y+h)))]\,m(\dd y)\\
 &\qquad+\lambda\int_\T J(x+h-(r+h))
   \log\!\left(\int_\T J(r+h-(y+h))\,m(\dd y)\right)\dd r\\
 &\quad=a\int_\T[1-\cos(2\pi(x-y))]\,m(\dd y)
   +\lambda\int_\T J(x-r)\log\!\left(\int_\T J(r-y)\,m(\dd y)\right)\dd r=F(x,m).
\end{aligned}
\]
Similarly, the terminal cost satisfies
\[
 G(x+h,(\operatorname{id}+h)_\#m)
 =\int_\T J(x+h-(y+h))\,m(\dd y)=G(x,m).
\]
These identities hold for all
$(x,h,m)\in\T\times\T\times\Ptwo(\T)$.

\paragraph{Reduction to a deterministic HJB-FP system.}

Fix $(t_0,m)\in[0,T)\times\Ptwo(\T)$ and let
$(u_s,m_s,Z_s)$ solve the stochastic HJB-FP
system~\eqref{eq:app-stochastic-mfg} with
$m_{t_0}=m$. Let $\eta_s=\sqrt{2\beta}(B_s-B_{t_0})$ and define
\[
 \widetilde u(s,y)=u_s(y+\eta_s),\qquad
 \widetilde m_s=(\operatorname{id}-\eta_s)_\#m_s.
\]
If $m_s$ has density $\rho_s$, then $\widetilde m_s$ has density
$\widetilde\rho(s,y)=\rho_s(y+\eta_s)$.
By translation invariance, $F(y+\eta_s,m_s)=F(y,\widetilde m_s)$
and $G(y+\eta_T,m_T)=G(y,\widetilde m_T)$.

For fixed $y$, set $x_s=y+\eta_s$.
Since $\dd x_s=\sqrt{2\beta}\,\dd B_s$
and $\dd[x]_s=2\beta\,\dd s$, applying
\textcolor{black}{the It\^o--Wentzell formula} to $u_s(x_s)$ gives
\begin{align*}
\dd\widetilde u(s,y)
={}&\Bigl[
 -(\nu+\beta)\partial_{xx}u_s
 +\tfrac12|\partial_xu_s|^2
 -F(x,m_s)\\
&\quad-\sqrt{2\beta}\,\partial_xZ_s
 +\beta\partial_{xx}u_s
 +\sqrt{2\beta}\,\partial_xZ_s
 \Bigr]_{x=x_s}\dd s
 +\Bigl[
 Z_s+\sqrt{2\beta}\,\partial_xu_s
 \Bigr]_{x=x_s}\dd B_s.
\end{align*}
Defining $\widetilde Z_s(y)=Z_s(y+\eta_s)
+\sqrt{2\beta}\,\partial_y\widetilde u(s,y)$, we obtain
\begin{equation}
\dd\widetilde u(s,y)
=\Bigl[
 -\nu\partial_{yy}\widetilde u(s,y)
 +\tfrac12|\partial_y\widetilde u(s,y)|^2
 -F(y,\widetilde m_s)
 \Bigr]\dd s+\widetilde Z_s(y)\dd B_s.
\label{eq:app-shifted-hjb}
\end{equation}

Applying the same formula to the population density
$\rho_s(x_s)$ gives
\begin{align*}
\dd\widetilde\rho(s,y)
={}&\Bigl[
 (\nu+\beta)\partial_{xx}\rho_s
 +\partial_x(\rho_s\partial_xu_s)
 +\beta\partial_{xx}\rho_s
 -2\beta\partial_{xx}\rho_s
 \Bigr]_{x=x_s}\dd s\\
&+\Bigl[
 -\sqrt{2\beta}\,\partial_x\rho_s
 +\sqrt{2\beta}\,\partial_x\rho_s
 \Bigr]_{x=x_s}\dd B_s.
\end{align*}
The martingale terms cancel, and the diffusion
coefficient reduces to $\nu$. Hence
\begin{equation}
\partial_s\widetilde\rho(s,y)
=\nu\partial_{yy}\widetilde\rho(s,y)
+\partial_y\bigl(
 \widetilde\rho(s,y)
 \partial_y\widetilde u(s,y)
\bigr),\qquad \forall (s,y)\in(t_0,T)\times\T.
\label{eq:app-shifted-fp}
\end{equation}

Since $\eta_{t_0}=0$, the initial distribution
satisfies $\widetilde m_{t_0}=m$.
At the terminal time, translation invariance gives
\[
\widetilde u(T,y)
=u_T(y+\eta_T)
=G(y+\eta_T,m_T)
=G(y,\widetilde m_T),
\qquad \forall y\in\T.
\]

It remains to show that $\widetilde Z=0$. Since~\eqref{eq:app-stochastic-mfg}
is invariant under simultaneous translations of the state and the population
distribution, uniqueness gives
$U(s,x+h,(\operatorname{id}+h)_\#m)=U(s,x,m)$, $\forall h\in\T$.
Differentiating with respect to $h$ at $h=0$, we obtain
$\partial_x U(s,x,m)+\int_\T D_mU(s,x,m,z)\,m(\dd z)=0$.
Taking $m=m_s$ and using~\eqref{eq:app-master-representation}
and~\eqref{eq:app-equilibrium-z}, we get
$\widetilde Z_s(y)=Z_s(x_s)+\sqrt{2\beta}\,\partial_xu_s(x_s)=0$.
Thus~\eqref{eq:app-shifted-hjb} and~\eqref{eq:app-shifted-fp}, together
with the above initial and terminal conditions, give the deterministic
system~\eqref{eq:common-reference-system}.

\section{Monotonicity of the two-dimensional costs}
\label{app:displacement-monotonicity}
This section shows that the running and terminal costs
in~\eqref{eq:example-displacement-cost} are displacement monotone and
that the running cost does  not satisfy the Lasry--Lions monotonicity.

\paragraph{Displacement monotonicity.}
We use the displacement monotonicity condition in
\cite{GangboMeszarosMouZhang}. For each cost $C=F$ or $G$,
we must show that
\[
 \mathbb E\bigl[
 (\nabla_x C(X,m)-\nabla_x C(Y,n))\cdot(X-Y)
 \bigr]\geq0
\]
for all square-integrable random vectors $X$ and $Y$ on the same
probability space, with $m=\operatorname{Law}(X)$ and
$n=\operatorname{Law}(Y)$.

\paragraph{Running cost.}
Recall that the running cost has the form
$F(x,m)=0.002\int_{\R^2}\phi(x-y)m(\dd y)$, where
$\phi(r)=\sqrt{0.04+|r|^2}-0.2$ is even and convex.
To establish the displacement monotonicity of $F$, we
seek to use the monotonicity of $\nabla\phi$.

Let $X$ and $Y$ be square-integrable random vectors with
$m=\operatorname{Law}(X)$ and $n=\operatorname{Law}(Y)$,
and let $(X',Y')$ be an independent copy of $(X,Y)$.
By the definition of $F$ and the independence of
$(X',Y')$ from $(X,Y)$, we have
\[
 \begin{aligned}
 &\mathbb E\bigl[
 (\nabla_xF(X,m)-\nabla_xF(Y,n))\cdot(X-Y)
 \bigr]=0.002\,\mathbb E\Bigl[
 \bigl(\nabla\phi(X-X')-\nabla\phi(Y-Y')\bigr)
 \cdot(X-Y)
 \Bigr].
 \end{aligned}
\]
Since $\phi$ is even, $\nabla\phi$ is odd. Exchanging
$(X,Y)$ and $(X',Y')$ in the expectation gives
\[
 \begin{aligned}
 &\mathbb E\Bigl[
 \bigl(\nabla\phi(X-X')-\nabla\phi(Y-Y')\bigr)
 \cdot(X-Y)
 \Bigr]=-\mathbb E\Bigl[
 \bigl(\nabla\phi(X-X')-\nabla\phi(Y-Y')\bigr)
 \cdot(X'-Y')
 \Bigr].
 \end{aligned}
\]
Combining these two expressions, we obtain
\[
 \begin{aligned}
 &\mathbb E\bigl[
 (\nabla_xF(X,m)-\nabla_xF(Y,n))\cdot(X-Y)
 \bigr]\\
 =&0.001\,\mathbb E\Bigl[
 \bigl(\nabla\phi(X-X')-\nabla\phi(Y-Y')\bigr)
 \cdot\bigl((X-X')-(Y-Y')\bigr)
 \Bigr]\geq0,
 \end{aligned}
\]
where the inequality follows from the convexity of
$\phi$. Thus, $F$ satisfies displacement monotonicity.

\paragraph{Terminal cost.}
Recall that the terminal cost can be written as
$G(x,m)=0.03\,g(x)\cdot\mathbb E[g(X)]$ for $X\sim m$,
where
$g(x)=\bigl((1+x_2)^2,\,2\log\cosh(2x_1),\,2x_2^2\bigr)^\top$.
Let $X$ and $Y$ be square-integrable random vectors with
$m=\operatorname{Law}(X)$ and $n=\operatorname{Law}(Y)$.
Writing $a_k=\mathbb E[g_k(X)]$ and
$b_k=\mathbb E[g_k(Y)]$, we have
\begin{equation}
 \nabla_xG(X,m)=0.03\sum_{k=1}^3 a_k\nabla g_k(X),\qquad
 \nabla_xG(Y,n)=0.03\sum_{k=1}^3 b_k\nabla g_k(Y).
\end{equation}

The key observation is that each component $g_k$ is
nonnegative and convex. By convexity, we have
\begin{equation}
 \nabla g_k(X)\cdot(X-Y)\geq g_k(X)-g_k(Y),\qquad
 \nabla g_k(Y)\cdot(X-Y)\leq g_k(X)-g_k(Y).
\end{equation}
Since $a_k$ and $b_k$ are nonnegative, multiplying the
first inequality by $a_k$ and the second by $b_k$
and subtracting gives
\begin{align}
 &(a_k\nabla g_k(X)-b_k\nabla g_k(Y))
 \cdot(X-Y) \geq(a_k-b_k)(g_k(X)-g_k(Y)).
\end{align}
Taking expectations and using the definitions of
$a_k$ and $b_k$, we obtain
\begin{align}
 &\mathbb E\bigl[
 (a_k\nabla g_k(X)-b_k\nabla g_k(Y))
 \cdot(X-Y)\bigr]\geq(a_k-b_k)
 \mathbb E[g_k(X)-g_k(Y)]
 =(a_k-b_k)^2.
\end{align}
Consequently,
\begin{align}
 &\mathbb E\bigl[
 (\nabla_xG(X,m)-\nabla_xG(Y,n))\cdot(X-Y)
 \bigr]\notag\\
 &\qquad=0.03\sum_{k=1}^3
 \mathbb E\bigl[
 (a_k\nabla g_k(X)-b_k\nabla g_k(Y))
 \cdot(X-Y)\bigr]
 \geq0.03\sum_{k=1}^3(a_k-b_k)^2
 \geq0.
\end{align}
Thus, $G$ satisfies displacement monotonicity.

\paragraph{Lasry--Lions monotonicity.}
We now show that, despite its displacement monotonicity,
the running cost $F$ does not satisfy the Lasry--Lions
monotonicity condition~\cite{LasryLions}, which requires
\[
 \int_{\R^2}[F(x,m)-F(x,n)](m-n)(\dd x)\geq0,
 \qquad \forall m,n\in\Ptwo(\R^2).
\]
Consider two Dirac measures $m=\delta_a$ and $n=\delta_b$,
where $a,b\in\R^2$ and $a\ne b$.
Since $F(x,\delta_a)=0.002\,\phi(x-a)$ and $\phi$
is even with $\phi(0)=0$, we have
\begin{align*}
 &\int_{\R^2}[F(x,\delta_a)-F(x,\delta_b)]
 (\delta_a-\delta_b)(\dd x)=F(a,\delta_a)-F(a,\delta_b)
       -F(b,\delta_a)+F(b,\delta_b)\\
 &\quad=-0.004\,\phi(a-b)=-0.004\bigl(\sqrt{0.04+|a-b|^2}-0.2\bigr)<0.
\end{align*}
Hence, the running cost is displacement monotone but
not Lasry--Lions monotone.

\bibliographystyle{elsarticle-num-nodoi}
\bibliography{references}
% END MANUSCRIPT BLOCK: sections/references.tex
\end{document}